%% file: main.tex
\documentclass{article}
\usepackage[T1]{fontenc}
\usepackage{iclr2027_conference,times}

\IfFileExists{math_commands.tex}{\input{math_commands.tex}}{}

\usepackage{amsmath,amssymb,amsthm,mathtools}
\usepackage{booktabs}
\usepackage{graphicx}
\usepackage{wrapfig}
\usepackage{xcolor}
\usepackage{microtype}
\usepackage{placeins}
\usepackage{tikz}
\usetikzlibrary{arrows.meta,positioning,shapes.geometric}
\usepackage{hyperref}
\usepackage{url}
\usepackage{enumitem}
\usepackage{algorithm}
\usepackage{algpseudocode}

\usepackage[nameinlink,capitalize]{cleveref}
\crefname{equation}{Eq.}{Eqs.}
\Crefname{equation}{Eq.}{Eqs.}

\crefname{figure}{Fig.}{Figs.}
\Crefname{figure}{Fig.}{Figs.}

\crefname{section}{Sec.}{Secs.}
\Crefname{section}{Sec.}{Secs.}

\crefname{proposition}{Prop.}{Props.}
\Crefname{proposition}{Prop.}{Props.}

\crefname{algorithm}{Alg.}{Algs.}
\Crefname{algorithm}{Alg.}{Algs.}

\title{Coconut Tree: Adaptive Branching for\\Continuous Latent Reasoning}

\author{Benjamin Patrick Evans\textsuperscript{1}\qquad Sumitra Ganesh\textsuperscript{2}\qquad Leo Ardon\textsuperscript{1}\\
JPMorgan AI Research\\
\textsuperscript{1}\,London, UK\qquad \textsuperscript{2}\,New York, USA}
\iclrfinalcopy

\newcommand{\method}{\textsc{Coconut Tree}}
\newcommand{\coconut}{\textsc{Coconut}}
\newcommand{\codi}{\textsc{CoDI}}
\newcommand{\colar}{\textsc{CoLaR}}
\newcommand{\latenttts}{\textsc{LatentTTS}}
\newcommand{\separationquestion}{Value of distinct proposal states}
\newcommand{\allocationquestion}{Principled Allocation}
\newcommand{\efficiencyquestion}{Adaptive Efficiency}
\newcommand{\shared}{\mathrm{shared}}
\newcommand{\expandedstate}{\mathrm{expanded}}
\newcommand{\mode}{\mathrm{mode}}
\definecolor{ctgray}{HTML}{6F6F6F}
\definecolor{ctorange}{HTML}{D97706}
\definecolor{ctpurple}{HTML}{7B3294}
\definecolor{ctred}{HTML}{B2182B}
\providecommand{\R}{\mathbb{R}}

\providecommand{\1}{\mathbb{I}}

\newtheorem{definition}{Definition}
\newtheorem{proposition}{Proposition}
\newtheorem{remark}{Remark}

\begin{document}
\maketitle

\begin{abstract}
Continuous latent reasoning replaces verbalized intermediate steps with
hidden-state computation. This latent representation allows \emph{implicit}
representation of multiple reasoning chains in a single branch. We show that
a single branch can serve as a lossless implicit beam only if its state
preserves the distinctions between beams that require different futures. Motivated by the need to preserve distinctions that can affect
future outcomes, we introduce \method{}, a framework that maintains separate latent trajectories and adjusts
reasoning width at inference. Across \coconut{}, \codi{}, and \colar{}, distinct initial proposals improve coverage over an equal-compute shared-state control in all 24 evaluated settings. To allocate reasoning width, \method{} uses collision probabilities derived from the model's output-token distribution. A tight universal bound yields a stopping rule that exactly optimizes a penalised local coverage surrogate, whose only hyperparameter is a maximum branching width $B_{\max}$, without training or calibration. At fixed path counts, the stopping rule yields larger gains per added path than matched random allocation. The adaptive allocation consistently improves over the compute-matched fixed-width frontier. Live inference measurements on \coconut{} show that adaptive branching reduces wall-clock time by 13.6--60.0\% and estimated dense-model FLOPs by 50.3--84.1\% relative to fixed width $B=8$. The framework requires only separately continuable latent states and output-token probabilities. Thus, for each problem, \method{} automatically determines how many latent reasoning paths to explore.
\end{abstract}

\section{Introduction}

Chain-of-thought reasoning generates intermediate reasoning steps explicitly as text tokens \citep{wei2022cot}. In latent reasoning, the model instead performs intermediate computation by updating continuous hidden-state vectors \citep{hao2024coconut} without decoding each step into text. A single hidden state \emph{can} encode multiple candidate paths and propagate them across reasoning steps without explicitly instantiating a branch for each \citep{gozeten2025continuous}. However, the shared state may lose distinctions that matter for later reasoning.

Continuing candidate paths separately lets each trajectory
proceed from its own latent state. Recent work shows that exploring
multiple latent trajectories can improve reasoning performance at test time
\citep{you2025latenttts,xu2025softcotpp,wang2026gts}. These methods typically
fix the \emph{reasoning width}, the number of trajectories explored, across
problems within each evaluation run. This leaves open the question of \textbf{how many trajectories are worth exploring for each problem}. For example, one trajectory
may suffice for a straightforward problem, while a problem with several
plausible solution paths may benefit from exploring more.

\begin{figure}[!htb]
\centering
\input{figures/fig1}
\caption{\textbf{Latent reasoning methods.} \coconut{} uses one path,
\latenttts{} a fixed width, and \method{} (Ours) adapts paths based on predicted marginal
coverage gain.}
\label{fig:overview}
\end{figure}
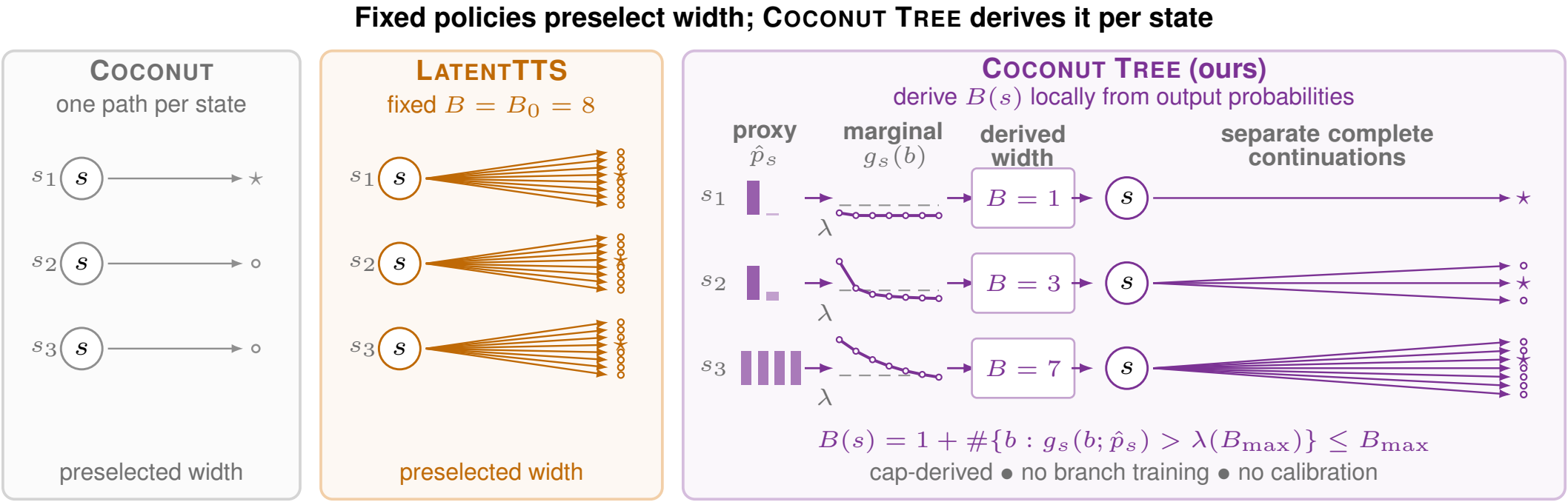

To address this, we introduce \method{}. We characterize \emph{when the implicit representation fails} by showing that two sets of candidate paths must remain distinguishable if they require different continuation outcomes. We then derive a rule for \emph{allocating reasoning width per problem}. When \method{} allocates multiple paths, it runs the remaining reasoning steps separately from each sampled proposal's latent state. At inference, \method{} treats the first trajectory's output probabilities as a proxy for unresolved futures and uses collision probabilities to estimate the marginal gain in target coverage from one more trajectory. It increases the width while the estimated gain exceeds a stopping threshold determined solely by the maximum permitted width $B_{\max}$, without additional calibration (\cref{fig:overview}). For example, under the same cap of $B_{\max}=8$, the rule might run one trajectory for a straightforward problem and three for one with several plausible alternatives, spending extra compute where it predicts larger coverage gains.


Our contributions address three questions:
\begin{itemize}[leftmargin=*,nosep]
    \item \textbf{\separationquestion.}
    When can distinct proposals improve latent reasoning?
    We identify two reasons to continue proposals separately. A shared state
    can lose distinctions that affect continuation outcomes, and different
    reasoning modes may have no single continuation that is optimal for all
    of them. At matched compute, continuing distinct initial proposals
    improves pass@$8$ over repeated continuations from a single proposal in
    all 24 evaluated conditions across \coconut{}, \codi{}, and \colar{}
    (\cref{tab:scaled-main,tab:architecture-generality}).

    \item \textbf{\allocationquestion.}
    How many trajectories should the model run?
    Under a self-consistent model of target coverage, we derive a
    collision-based stopping rule that exactly optimizes a local objective
    trading off expected coverage against the cost of additional paths.
    A tight distribution-free bound gives the smallest universal stopping
    threshold $\lambda(B_{\max})$ that guarantees the width cap $B_{\max}$.
    The cap is the allocation rule's only hyperparameter.

    \item \textbf{\efficiencyquestion.}
    Does per-problem allocation improve coverage at the same average cost?
    At matched mean path counts, adaptive allocation improves coverage over
    the fixed-width frontier on average across tasks for each evaluated model
    backend. In live \coconut{} inference, setting $B_{\max}=8$ reduces
    wall-clock time by 13.6--60.0\% and estimated dense-model FLOPs by
    50.3--84.1\% relative to running eight trajectories per problem.
\end{itemize}

\section{Related Work}

\textbf{Latent reasoning architectures} \coconut{} feeds its final hidden state back as its next input embedding
\citep{hao2024coconut}; CODI distills explicit reasoning into continuous states
\citep{shen2025codi}; and \colar{} learns dynamically compressed probabilistic
latent reasoning \citep{tan2025colar}. Other work adapts latent depth,
updates blocks of latent tokens in parallel, or regularizes latent-state semantics
\citep{ning2025adaptive,wuteng2025pccot,wei2025simcot}. LaTER combines latent
exploration with verification, while Latent Thought Flow models stochastic
variable-length trajectories \citep{li2026later,zou2026ltf}.
\textbf{Latent test-time scaling} In terms of scaling test-time compute, \latenttts{} introduces Monte Carlo dropout and additive Gaussian noise, then applies latent best-of-$N$ and fixed-width beam search to improve latent reasoning \citep{you2025latenttts}. SoftCoT++ creates diverse continuous thoughts \citep{xu2025softcotpp}. GTS learns a context-dependent Gaussian thought sampler while freezing the latent-reasoning backbone \citep{wang2026gts}. However, none determine width adaptively. \textbf{Adaptive branching} Adaptive branch width has primarily been studied outside latent reasoning.  Tree of Thoughts~\citep{yao2023tot} searches over explicit reasoning units. EDEN~\citep{evans2026eden} adapts token-level branch width using entropy, EAGer~\citep{scalena2026eager} branches at high-entropy token positions, and Decoding Tree Sketching~\citep{xu2026dts} selectively branches at
decision tokens. SEMIE~\citep{evans2026semie} adaptively branches over semantic continuations.

In contrast, \method{} uses R\'enyi-2 collision probabilities to estimate the coverage gain from adding another complete latent path and decide how many paths to run for each problem.

\section{Problem Setup}

Let $x$ be a prompt and $s_0\in\mathcal S$ its initial latent state. A state may
contain a recurrent hidden vector, latent tokens, masks, and a branch-specific
KV cache. A latent reasoner advances as
$s_{\ell+1}=F_\theta(s_\ell;\xi_\ell)$,
where $\xi_\ell$ denotes optional stochasticity. Language is generated after a
stopping time $\tau$: $y\sim p_\theta(y\mid x,s_\tau)$. This interface covers recurrent latent reasoning and block-based variants. A
completed path runs its remaining latent transitions and terminal prediction
procedure. In our experiments, the latter returns an answer by selecting the
highest-scoring candidate or by decoding until a model-defined termination
token or fixed length limit.

\paragraph{Branch width as a conditional-compute decision}

Let $B_{\max}$ be the sole resource parameter,
$\mathcal B=\{1,\ldots,B_{\max}\}$ the integer widths, and
$\mathcal T_b(s)=(a_1,\ldots,a_b)$ the task-normalized predictions from $b$
completed paths. For a task with target $Y$, their
realized target coverage is:
\[
G_b(\mathcal T_b(s),Y)
=\1\{\exists i\leq b:a_i=Y\}.
\]
An adaptive policy maps the current state to a state-dependent width
$B(s)\in\mathcal B$.

\coconut{} fixes $B(s)=1$, \latenttts{} fixes
$B(s)=B_0>1$, and \method{} chooses $B(s)$ per problem
(\cref{fig:overview}). We ask whether one state can preserve and update every
explicit-beam future and, if not, whether a statistic available before expansion
can allocate width without observing $Y$.

\paragraph{Complete paths and the shared-state control}

At state $s$, for any width $B\leq B_{\max}$, a proposal operator draws
$B$ candidate successor states and their caches:
$
\mathcal P(s;B)=\{(\tilde s_i,\tilde c_i)\}_{i=1}^{B}.
$

The \emph{independent} policy applies all remaining latent transitions to each
pair $(\tilde s_i,\tilde c_i)$ separately. The \emph{shared} control constructs
$B$ copies of one proposal and applies the same number of stochastic
transitions. The controls therefore match width, horizon, answer-scoring work,
and downstream random-number state; they differ only in whether the initial
state and cache are distinct.

Writing $z_i=\1\{a_i=Y\}$ for the success of path $i$, nested coverage for
$K\leq B$ is
\begin{equation}\label{eqPassK}
\operatorname{pass@}K
=G_K(\mathcal T_K(s),Y)
=\max_{1\leq i\leq K}z_i.
\end{equation}

\section{When and How to Branch in Latent Space}
\label{sec:implicit-beam}

We first address
\textbf{\separationquestion} by asking
when one latent state is equivalent to an explicit beam, then characterize its
failure and show when separate future computation has strict value. We then
turn to \textbf{\allocationquestion} and derive a single parameter allocation rule.

\subsection{When width one is a lossless implicit beam}

Represent an explicit latent beam as a discrete probability distribution over
latent states:
\begin{equation}
 \mu=\sum_{k=1}^{B}\pi_k\delta_{h_k},
 \qquad \pi_k\geq0,\quad \sum_k\pi_k=1,
\end{equation}
where $\delta_h$ denotes the Dirac measure concentrated at $h$. For a
\emph{deterministic} continuation $C$\footnote{The definition is stated for deterministic $C$ and $\Psi$ for clarity. For stochastic transitions, branchwise continuation induces a Markov kernel
over beams, and dynamic closure requires equality in distribution between the width-one update and the 
single-state representation of the explicitly continued beam.}, applying $C$ to each beam state yields the
pushforward distribution
$
 C_{\#}\mu=\sum_{k=1}^{B}\pi_k\delta_{C(h_k)}
$.

\begin{definition}[Lossless implicit latent beam]
\label{def:implicit-beam}
Let $\Phi$ map an explicit beam to a single latent state, let
$\Psi:\mathcal S\to\mathcal S$ be the width-one transition, and let $O$ be the
required continuation outcome. The mapping $\Phi$ is lossless for the considered beam class if there
exists an outcome map $R$ such that, for every beam $\mu$,
\begin{equation}
\Psi(\Phi(\mu))=\Phi(C_{\#}\mu),
\qquad
R(\Phi(\mu))=O(\mu).
\label{eq:implicit-beam}
\end{equation}
The first identity is dynamic closure and the second is outcome sufficiency.
Together they make width-one and explicit propagation equivalent at every
horizon.
\end{definition}

The continuation outcome may be an answer distribution, a set of reachable
answers, or the best terminal value among branches, so the definition includes pass@$K$ (from \cref{eqPassK}). This equivalence is possible in principle. With sufficient dimension, $\Phi$
could concatenate all weighted states and $\Psi$ could apply $C$ blockwise. Such a
state is width one in layout but has not compressed away the beam's information.

\begin{remark}[A same-size state cannot represent every arbitrary beam]
Suppose $B>1$, each $h_k$ ranges over a $d$-dimensional open set, and $\Phi$ is a
continuous map into one $d$-dimensional state. Ordered beams with fixed weights
contain an open subset of $\R^{Bd}$, so invariance of dimension rules out an
injective $\Phi:\R^{Bd}\rightarrow\R^d$. Exact same-size representation remains possible
for a lower-dimensional task family or when all beams that $\Phi$
conflates have the same continuation outcome.
\end{remark}

\subsection{Failure through representational conflation}

A beam-to-state map \emph{conflates} two beams when it maps them to the same latent
state. Such conflation is harmful when the beams require different continuation
outcomes.

\begin{proposition}[Future-relevant conflation criterion]
\label{prop:conflation}
For horizon $t$, suppose two beams $\mu$ and $\nu$ satisfy
\begin{equation}
\Phi(\mu)=\Phi(\nu)
\quad\text{but}\quad
O(C_{\#}^{t}\mu)\ne O(C_{\#}^{t}\nu).
\label{eq:conflation}
\end{equation}
Then no width-one procedure that starts from $\Phi(\cdot)$ and uses a common transition kernel and outcome rule can match the required outcomes for both beams.
\end{proposition}

\begin{proof}
Both beams start from the same state $h=\Phi(\mu)=\Phi(\nu)$. Under a common transition kernel, they induce the same
trajectory distribution and therefore the same outcome distribution,
which cannot match both required outcomes in \cref{eq:conflation}.
\end{proof}

\Cref{prop:conflation} gives a necessary condition for lossless implicit branching: the representation must preserve every distinction between beams
that changes a required continuation outcome.

\paragraph{Illustrative special case: mean compression.}
The conflation criterion is representation-agnostic. To make one possible
failure concrete, consider compressing a beam to its weighted mean,
$\Phi_{\mathrm{mean}}(\mu)=\sum_k\pi_kh_k$. Dynamic closure of this mean
representation would require averaging before continuation to match continuing
each beam state and averaging afterward:
$
C\!\left(\sum_k\pi_kh_k\right)=\sum_k\pi_kC(h_k).
$
For continuous $C$, this equality holds for every finite beam iff $C$ is
affine. The two-state case requires $C$ to preserve every convex combination,
which characterizes continuous affine maps; affine maps satisfy the equality
directly. Thus every non-affine continuation admits some beam for which
averaging before continuation differs from averaging afterward.

\begin{figure}[!htb]
\centering
\begin{minipage}[t]{.45\linewidth}
\centering
\textbf{(a) When one state is sufficient}\par\smallskip
\begin{tikzpicture}[
    font=\scriptsize,
    box/.style={draw, rounded corners, minimum width=1.7cm,
                minimum height=.58cm, align=center},
    arr/.style={-{Latex[length=1.6mm]}, semithick}
]
\node[box] (beam0) at (0,1.25) {explicit beam\\$\mu_\ell$};
\node[box] (beam1) at (3.6,1.25) {continued beam\\$C_{\#}\mu_\ell$};
\node[box] (state0) at (0,0) {single state\\$\Phi(\mu_\ell)$};
\node[box] (state1) at (3.6,0) {updated state\\$\Psi(\Phi(\mu_\ell))$};
\draw[arr] (beam0) -- node[above,font=\scriptsize] {continue branches} (beam1);
\draw[arr] (beam0) --
    node[midway, fill=white, inner xsep=2pt, inner ysep=1pt]
    {represent as one state}
    (state0);
\draw[arr] (beam1) --
    node[midway, fill=white, inner xsep=2pt, inner ysep=1pt]
    {represent as one state}
    (state1);
\draw[arr] (state0) -- node[below,font=\scriptsize] {width-one update} (state1);
\node[draw=ctgray, fill=ctgray!6, rounded corners,
      text=ctgray, inner sep=2.5pt] at (1.8,-.78)
      {$\Psi(\Phi(\mu_\ell))=\Phi(C_{\#}\mu_\ell)$};
\end{tikzpicture}
\end{minipage}\hfill
\begin{minipage}[t]{.53\linewidth}
\centering
\textbf{(b) Illustrative mean-compression failure for $C(h)=h^2$}\par\smallskip

\begin{tikzpicture}[
    font=\scriptsize,
    box/.style={
        draw,
        rounded corners,
        minimum width=1.35cm,
        minimum height=.62cm,
        align=center
    },
    arr/.style={
        -{Latex[length=1.6mm]},
        semithick
    },
    oplabel/.style={
        font=\tiny,
        fill=white,
        inner xsep=2pt,
        inner ysep=1pt
    }
]

\node[
    anchor=e,
    align=right,
    font=\tiny,
    text=ctgray
] at (-.78,1.25) {compress\\to mean};

\node[box] (modes0) at (0,1.25)
    {beam $\mu_{\pm}$\\$\{-1,+1\}$};

\node[box] (state0) at (2.10,1.25)
    {compressed state\\$h=0$};

\node[
    box,
    draw=ctred,
    fill=ctred!6
] (bad) at (4.35,1.25)
    {result $0$\;\textcolor{ctred}{$\boldsymbol{\times}$}};

\draw[arr,ctgray!75] (modes0) -- (state0);
\draw[arr,ctgray!75] (state0) -- (bad);

\node[oplabel,text=ctgray] at (1.05,1.68)
    {$\Phi_{\mathrm{mean}}$};

\node[oplabel,text=ctgray] at (3.23,1.68)
    {$C$};

\node[
    anchor=e,
    align=right,
    font=\tiny,
    text=ctpurple!85!black
] at (-.78,0) {continue\\separately};

\node[box] (modes1) at (0,0)
    {beam $\mu_{\pm}$\\$\{-1,+1\}$};

\node[box] (states1) at (2.10,0)
    {separate states\\$\{1,1\}$};

\node[
    box,
    draw=ctpurple,
    fill=ctpurple!7
] (good) at (4.35,0)
    {result $1$\;\textcolor{ctpurple}{$\checkmark$}};

\draw[arr,ctpurple!85!black] (modes1) -- (states1);
\draw[arr,ctpurple!85!black] (states1) -- (good);

\node[oplabel,text=ctpurple!85!black] at (1.05,.43)
    {$C_{\#}$};

\node[oplabel,text=ctpurple!85!black] at (3.23,.43)
    {$\Phi_{\mathrm{mean}}$};

\node[
    align=center,
    font=\tiny,
    text=ctgray
] at (2.10,-.76)
    {same beam, different result:\\
     compression and continuation do not commute};

\end{tikzpicture}

\end{minipage}
\caption{\textbf{Width-one implicit beams.}
\textbf{(a)} A one-state representation is lossless when representation and
continuation commute while preserving outcomes.
\textbf{(b)} In an illustrative special case, averaging before nonlinear
continuation loses a distinction preserved by separate continuation.}
\label{fig:implicit-beam}
\end{figure}
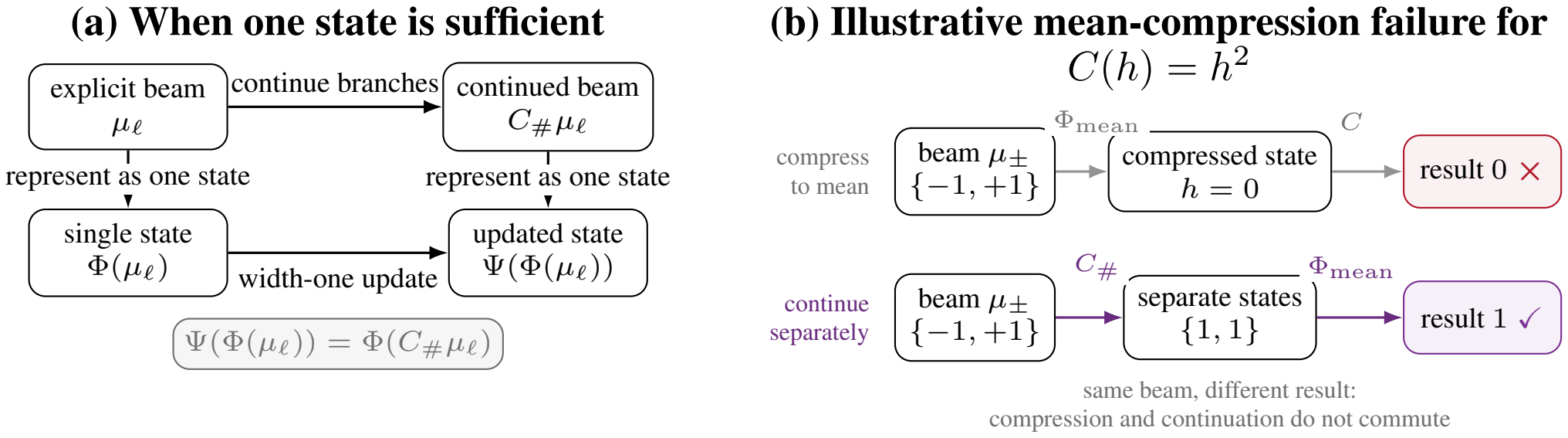

For example, let $C(h)=h^2$. The beams
$\mu_0=\delta_0$ and
$\mu_{\pm}=\tfrac12\delta_{-1}+\tfrac12\delta_1$ both have mean zero. After
branchwise continuation, however, their means are zero and one, respectively,
as shown in \cref{fig:implicit-beam}.

\subsection{When separate computation has strict value}

Even if one state preserves several modes, a single future computation may
not serve them all. Let mode $r_k$ have probability $\pi_k$, let $u$ denote a choice of
subsequent computation, and let $Q(r_k,u)\in\mathbb R$ score its terminal
outcome, with larger scores preferred. In the \emph{shared} regime, one
$u$ is chosen without access to the mode, and $V_{\shared}$ is the best
expected value under this restriction. In the \emph{expanded} regime,
the choice of $u$ can depend on the mode, yielding expected value
$V_{\expandedstate}$:

\par\noindent
\begin{minipage}[c]{0.48\linewidth}
\begin{equation}
 V_{\shared}=\max_u\sum_k\pi_kQ(r_k,u).
 \label{eq:shared-value}
\end{equation}
\end{minipage}\hfill%
\begin{minipage}[c]{0.48\linewidth}
\begin{equation}
 V_{\expandedstate}=\sum_k\pi_k\max_uQ(r_k,u).
 \label{eq:expanded-value}
\end{equation}
\end{minipage}
\par\vspace{-0.6em}

Their difference, $\Delta_{\mode}=V_{\expandedstate}-V_{\shared}$, is the value of mode-specific future computation.

\begin{proposition}[Value of mode-specific continuation]
\label{prop:branch-value}
Assume the maxima in
\cref{eq:shared-value,eq:expanded-value} are attained. Then
$\Delta_{\mode}\geq0$. Moreover, $\Delta_{\mode}=0$ if and only if there exists one
computation $u^\star$ that maximizes $Q(r_k,u)$ for every positive-mass mode.
Thus, mode-specific continuation has strictly greater value exactly when no
such common optimizer exists.
\end{proposition}

\begin{proof}
For any shared computation $u$,
\[
V_{\expandedstate}-\sum_k\pi_kQ(r_k,u)
=
\sum_k\pi_k\!\left[\max_v Q(r_k,v)-Q(r_k,u)\right]\geq0.
\]
Because this inequality holds for every $u$, maximizing its
shared-computation term over $u$ gives $\Delta_{\mode}\geq0$. If a common
optimizer exists, equality follows. Conversely, if equality holds, let
$u^\star$ attain $V_{\shared}$. The nonnegative sum above must then be zero,
forcing every bracketed term to vanish for each positive-mass mode. Therefore,
$u^\star$ optimizes every such mode.
\end{proof}

This proposition isolates the computational limitation of a shared
continuation. A single state may preserve multiple modes yet remain
suboptimal if those modes require different future computations. Multiple modes alone therefore do not justify branching. \Cref{prop:conflation} motivates preserving distinctions between proposals
that can affect their outcomes. \Cref{prop:branch-value} motivates allowing
later computation to depend on those distinctions. Together, these
propositions motivate keeping paths separate during inference.

\subsection{\allocationquestion: From future modes to adaptive width}
\label{sec:collision-width}

The preceding results motivate separate continuation. To set the width, we model the unresolved futures at state
$s$ as a distribution over future-equivalence modes and
use the probability that $B$ independent paths reach the target mode as
the coverage term in our local allocation objective. The conflation criterion in \cref{prop:conflation} concerns distinctions between beams that the state representation loses. The collision probability below
measures redundancy among the modes still reachable from $s$.

At state $s$, write $p_s=p(\cdot\mid s)$, with
$p_{s,i}=\Pr(M=i\mid s)$. Its order-two R\'enyi effective support is
\begin{equation}
 H_2(M\mid s)=-\log\sum_i p_{s,i}^2,
 \qquad
 D_2(p_s)=\exp H_2(M\mid s)=\frac{1}{\sum_i p_{s,i}^2}.
 \label{eq:collision-effective-count}
\end{equation}
Here $\sum_i p_{s,i}^2$ is the probability that two independent continuations
share a mode, making $D_2(p_s)$ the effective number of modes with substantial
probability mass.

We use self-consistency as a calibration model: conditional on $s$, the same
distribution represents uncertainty about the target mode and the modes
reached by sampled paths.

\begin{proposition}[Self-consistent semantic coverage]
\label{prop:self-consistent-coverage}
Let $M^\star$ denote the \emph{target mode}: the
future-equivalence mode that produces the correct task outcome. Let $M_1,\ldots,M_B$ denote the modes reached by $B$
sampled complete paths. Under the self-consistent model, suppose
$M^\star,M_1,\ldots,M_B$ are independent draws from $p_s$. Then the
probability that at least one of the $B$ paths reaches $M^\star$ is:
\begin{equation}
 C_B(p_s)
 =\Pr\!\left(M^\star\in\{M_1,\ldots,M_B\}\mid s\right)
 =\sum_i p_{s,i}\left[1-(1-p_{s,i})^B\right].
 \label{eq:self-consistent-coverage}
\end{equation}
The marginal coverage gain from adding path $B+1$ is
\begin{equation}
 g_s(B)=C_{B+1}(p_s)-C_B(p_s)
 =\sum_i p_{s,i}^2(1-p_{s,i})^B.
 \label{eq:collision-marginal-gain}
\end{equation}
In particular, width-one coverage equals the collision probability:
$C_1(p_s)=\sum_i p_{s,i}^2=1/D_2(p_s)$.
\end{proposition}

\begin{proof}
Conditioned on $M^\star=i$, none of the $B$ sampled paths reaches it with
probability $(1-p_{s,i})^B$. Averaging the complement over
$M^\star\sim p_s$ gives $C_B(p_s)$; subtracting consecutive widths gives
$g_s(B)$. Setting $B=1$ and using the definition of $D_2$ gives the final
identity.
\end{proof}

For $J$ balanced modes, $D_2(p_s)=J$, and using $B=J$ paths gives
$C_J(p_s)=1-(1-1/J)^J\to1-e^{-1}$. Within this coverage model, we choose a width by trading
off expected coverage against the cost of additional paths. Because $g_s(B)$ is the expected coverage gain from the next path, the rule adds paths while this gain exceeds the per-path penalty
$\lambda$. We derive the penalty from a tight distribution-free bound,
leaving $B_{\max}$ as the only user-specified parameter: 
\begin{equation}
 \lambda(B_{\max})=
 \frac{B_{\max}^{B_{\max}}}{(B_{\max}+1)^{B_{\max}+1}},
 \qquad
 B(s)=\min\operatorname*{arg\,max}_{B\in\mathbb N_{\geq1}}
 \left\{C_B(p_s)-\lambda(B_{\max})(B-1)\right\}.
 \label{eq:collision-marginal-allocation}
\end{equation}

\begin{proposition}[Optimal local stopping]
\label{prop:collision-marginal-allocation}
For every mode distribution $p_s$ and integer $B\geq1$,
\begin{equation}
 g_s(B)\leq \frac{B^B}{(B+1)^{B+1}},
 \label{eq:universal-collision-bound}
\end{equation}
and the bound is tight. The exact solution to
\cref{eq:collision-marginal-allocation} is
\begin{equation}
 B(s)=1+\sum_{b=1}^{\infty}\1\!\left\{
 g_s(b)>\lambda(B_{\max})\right\}\leq B_{\max}.
 \label{eq:collision-stopping-rule}
\end{equation}
Moreover, no smaller universal stopping threshold guarantees this cap.
\end{proposition}

\begin{proof}
Writing
$g_s(B)=\sum_i p_{s,i}[p_{s,i}(1-p_{s,i})^B]$ and using
$\sum_i p_{s,i}=1$ gives
\[
 g_s(B)\leq\max_{0\leq x\leq1}x(1-x)^B
 =\frac{B^B}{(B+1)^{B+1}}.
\]
The maximum occurs at $x=1/(B+1)$ and is attained by the uniform distribution
over $B+1$ modes. Because the bound decreases with $B$, no marginal at
$b\geq B_{\max}$ exceeds $\lambda(B_{\max})$. Conversely, for the uniform
distribution over $B_{\max}+1$ modes,
$g_s(B_{\max})=\lambda(B_{\max})$, so any smaller threshold would admit width
$B_{\max}+1$. Finally,
\[
 g_s(B)-g_s(B+1)
 =\sum_i p_{s,i}^3(1-p_{s,i})^B\geq0,
\]
so the objective is discrete-concave. Its smallest maximizer therefore
includes exactly those successive paths for which
$g_s(b)>\lambda(B_{\max})$; the strict inequality breaks ties toward less
compute.
\end{proof}

\begin{algorithm}[!htb]
\footnotesize
\caption{\method{}: adaptive complete-path inference}
\label{alg:adaptive-inference}
\begin{algorithmic}[1]
\algtext*{EndIf}
\algtext*{EndWhile}
\algtext*{EndFor}

\Require Prompt $x$, latent reasoner $F_\theta$, maximum width $B_{\max}$
\Ensure Task-normalized predictions $\mathcal T_B=(a_1,\ldots,a_B)$

\State $s_0\gets\Call{Initialize}{x}$;
    $(a_1,\mathcal L)\gets
    \Call{CompletePath}{\operatorname{copy}(s_0),\mathrm{det}}$

\If{a finite candidate set is available}
    \State $\hat p_{s_0,j}\gets
        \exp(S_j)/\sum_m\exp(S_m)$
        \Comment{Scores from $\mathcal L$}
\Else
    \State $t^*\gets
        \min\operatorname*{arg\,max}_{t\in\mathcal I}D_2(q_{s_0,t})$;
        $\hat p_{s_0}\gets q_{s_0,t^*}$
        \Comment{Probabilities from $\mathcal L$}
\EndIf

\State $\lambda\gets
    B_{\max}^{B_{\max}}/(B_{\max}+1)^{B_{\max}+1}$;
    $B\gets1$
\While{$B<B_{\max}$ and
    $\sum_j\hat p_{s_0,j}^{\,2}(1-\hat p_{s_0,j})^B>\lambda$}
    \State $B\gets B+1$
\EndWhile

\If{$B>1$}
    \State $\{(\tilde s_i,\tilde c_i)\}_{i=2}^{B}
        \gets\mathcal P(s_0;B-1)$
        \Comment{Fresh stochastic proposals}
    \For{$i=2,\ldots,B$}
        \Comment{Independent; may be batched}
        \State $(a_i,\cdot)\gets
            \Call{CompletePath}{(\tilde s_i,\tilde c_i),\mathrm{stoch}}$
    \EndFor
\EndIf

\State \Return $\mathcal T_B=(a_1,\ldots,a_B)$
\end{algorithmic}
\end{algorithm}

\paragraph{Inference procedure.}
The proposed approach is detailed in \cref{alg:adaptive-inference}.
A deterministic first path provides prediction $a_1$ and recorded
scores or probabilities $\mathcal L$. These determine a fixed proxy $\hat p_{s_0}$ and total width $B$, including
the first path. The remaining $B-1$ paths use fresh stochastic proposals from $s_0$. 
Motivated by \cref{prop:conflation,prop:branch-value}, we continue
each sampled proposal independently from its own latent state, so that
the information carried by each proposal can guide its continuation. Allocation requires neither an additional model pass nor access to $Y$. Here $S_j$ is candidate $j$'s sequence log-likelihood, and $q_{s_0,t}$ is
the full-vocabulary next-token distribution at eligible generated position
$t\in\mathcal I$ of the first path. For open-answer tasks, we use the distribution at the eligible position
with the largest R\'enyi-2 effective support $D_2$. The use of token
uncertainty as a signal is motivated by evidence from explicit
chain-of-thought that high-entropy token positions can mark reasoning
forks and that exploring alternative tokens can reveal different
reasoning paths \citep{wang2025forkingtokens,wangzhou2024cotdecoding}.

\paragraph{Practical assumption.}
\Cref{prop:self-consistent-coverage} assumes that the target mode and the modes reached by the sampled paths are independent draws from a
common distribution. For the inference procedure above, we run a deterministic first path and sample subsequent paths with dropout. We compute the allocation
score by substituting the first-path proxy $\hat p_{s_0}$ for $p_s$
in \cref{eq:collision-marginal-gain}. Our empirical assumption is that,
at a fixed path count, higher scores predict larger expected coverage
gains from another dropout path. \Cref{fig:branch-score-validation}
tests this prediction.

The optimality guarantee in \cref{prop:collision-marginal-allocation}
applies to the i.i.d.\ coverage surrogate. The width cap holds for
any proxy distribution. Implementation details appear in
Appendix~\ref{sec:path-generation}.

\section{Experimental Validation}
\label{sec:experiments}

We evaluate publicly released \coconut{} checkpoints (124M GPT-2 and 1B Llama-3.2 backbones) on ProsQA, MultiArith, GSM8K, GSM-Hard, and SVAMP using pass@$K$,
then test architectural transfer with released \codi{} and \colar{}
checkpoints. For separation, independent and shared arms use exactly matched
model compute. For allocation, adaptive policies are compared with the
\emph{compute-matched fixed-width frontier}: the upper envelope of fixed-width
policies $B\in\mathcal B$, interpolated at the adaptive policy's mean path
count. This is the best input-agnostic fixed-width baseline at matched average
compute, so gains reflect separation or allocation rather than additional
compute. For allocation comparisons, we use mean completed-path count as the
compute proxy; wall-clock time and estimated FLOPs are evaluated separately to avoid implementation-specific details affecting (agnostic) compute comparisons. Full experimental details are given in
Appendix~\ref{sec:implementation-details}.

\paragraph{Experimental map.}
\Cref{secSeperation} tests whether distinct initial proposals improve coverage over repeated continuations from one proposal at matched compute.
\cref{secAdaptive} evaluates
\textbf{\efficiencyquestion}: it tests whether the
\textbf{\allocationquestion} rule converts that opportunity into better
coverage at matched average width. Additional validation appears in
\cref{secAdditional}, with full diagnostics and ablations in
Appendix~\ref{appendixAblate}.


\subsection{\separationquestion}\label{secSeperation}

\begin{figure}[!htb]
\centering
\includegraphics[width=\linewidth]{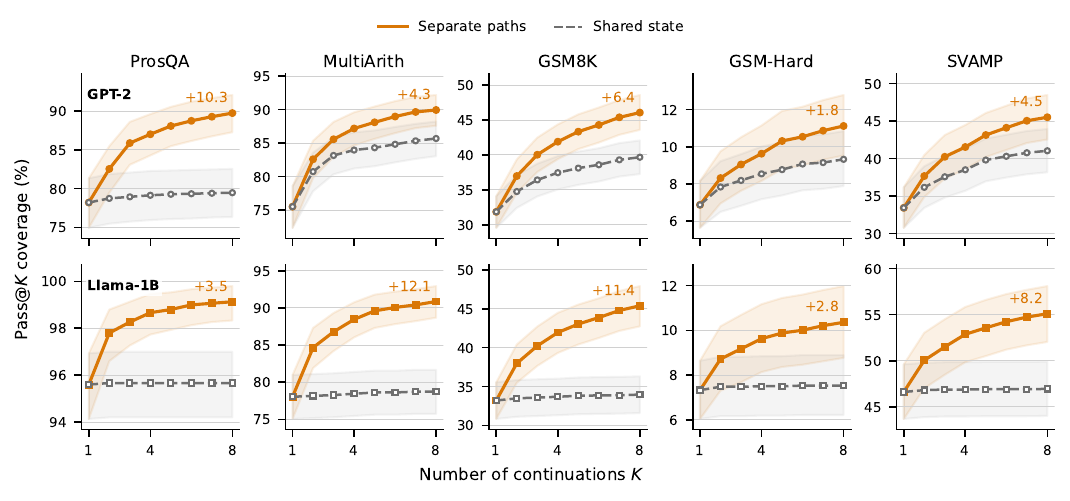}
\caption{
\textbf{Distinct initial proposals improve coverage.}
Pass@$K$ for distinct proposals (orange) and repeated continuations from
one proposal at matched compute (gray). Shading gives bootstrap 95\%
intervals. Annotations give the paired gap at $K=8$.}
\label{fig:separation-sweep}
\end{figure}

\begin{table}[!htb]
\centering
\scriptsize
\caption{\textbf{\separationquestion.} Pass@8 for width-one, equal-compute
shared-state, and separate-state continuation.
$\Delta=\mathrm{Separate}-\mathrm{Shared}$; [brackets] give paired 95\% intervals.}
\label{tab:scaled-main}
\setlength{\tabcolsep}{2.pt}
\renewcommand{\arraystretch}{0.96}
\resizebox{0.95\linewidth}{!}{%
\begin{tabular}{@{}llccrlccr@{}}
\toprule
& \multicolumn{4}{c}{\textbf{GPT-2 (124M)}}
& \multicolumn{4}{c}{\textbf{Llama-3.2 (1B)}} \\
\cmidrule(lr){2-5}\cmidrule(l){6-9}
\textbf{Dataset}
& $\boldsymbol{B=1}$
& \textcolor{ctgray}{%
    \shortstack{\textbf{Shared}\\$\boldsymbol{(B=8)}$}}
& \textcolor{ctorange}{%
    \shortstack{\textbf{Separate}\\$\boldsymbol{(B=8)}$}}
& $\boldsymbol{\Delta}$ \textbf{[95\% CI]}
& $\boldsymbol{B=1}$
& \textcolor{ctgray}{%
    \shortstack{\textbf{Shared}\\$\boldsymbol{(B=8)}$}}
& \textcolor{ctorange}{%
    \shortstack{\textbf{Separate}\\$\boldsymbol{(B=8)}$}}
& $\boldsymbol{\Delta}$ \textbf{[95\% CI]} \\
\midrule
ProsQA & 79.4\% & 79.5\% & \textbf{89.7\%} & \textbf{$+10.3\ [8.3,12.3]$}
       & 97.6\% & 95.7\% & \textbf{99.1\%} & \textbf{$+3.5\ [2.4,4.7]$} \\
MultiArith & 80.9\% & 85.7\% & \textbf{89.9\%} & \textbf{$+4.3\ [3.1,5.5]$}
       & 84.0\% & 78.7\% & \textbf{90.9\%} & \textbf{$+12.1\ [10.1,14.1]$} \\
GSM8K & 34.0\% & 39.7\% & \textbf{46.1\%} & \textbf{$+6.4\ [5.4,7.5]$}
       & 36.1\% & 34.0\% & \textbf{45.4\%} & \textbf{$+11.4\ [10.1,12.8]$} \\
GSM-Hard & 7.7\% & 9.3\% & \textbf{11.1\%} & \textbf{$+1.8\ [1.3,2.4]$}
       & 8.2\% & 7.5\% & \textbf{10.4\%} & \textbf{$+2.8\ [2.2,3.6]$} \\
SVAMP & 35.6\% & 41.0\% & \textbf{45.5\%} & \textbf{$+4.5\ [3.5,5.5]$}
       & 48.5\% & 46.9\% & \textbf{55.1\%} & \textbf{$+8.2\ [6.9,9.4]$} \\
\bottomrule
\end{tabular}%
}
\end{table}

\Cref{prop:conflation,prop:branch-value} motivate testing whether later
computation benefits from starting with distinct proposal states.
At matched compute, \textcolor{ctorange}{Separate} starts from independently
sampled proposal state--cache pairs, while \textcolor{ctgray}{Shared} starts
from copies of one pair. Both arms use fresh dropout during continuation,
so even copies of the same pair can produce different trajectories.
The comparison measures the coverage benefit of diversity at the first
latent transition.

\Cref{fig:separation-sweep} reports pass@$K$ for
$K=1,\ldots,8$, and \cref{tab:scaled-main} summarizes the $K=8$
endpoint. Independent paths outperform both $B=1$ and the shared-state
control in all ten settings. At $K=8$, the gain over the shared-state
control ranges from 1.8 to 12.1 percentage points.

These checkpoints were trained natively at width one, putting pressure
on a single latent trajectory to carry the information needed for later
reasoning and answer prediction \citep{hao2024coconut}. Motivated by \cref{prop:conflation}, \method{} lets later computation use differences
between sampled proposals by continuing each from its own latent state.
The gains in \cref{tab:scaled-main} show that this design improves
coverage using the existing checkpoints, without additional training
or supervision.

\subsection{\efficiencyquestion}
\label{secAdaptive}

\begin{table}[!htb]
\centering
\scriptsize
\caption{\textbf{\efficiencyquestion.} \method{} at $B_{\max}=8$ versus its
compute-matched fixed-width frontier.
$\Delta=\method{}-\mathrm{Fixed}$; mean width gives realized cost.}
\label{tab:collision-marginal}
\setlength{\tabcolsep}{2.0pt}
\renewcommand{\arraystretch}{0.96}

\resizebox{.9\linewidth}{!}{%
\begin{tabular}{@{}llccrlccr@{}}
\toprule
& \multicolumn{4}{c}{\textbf{GPT-2 (124M)}}
& \multicolumn{4}{c}{\textbf{Llama-3.2 (1B)}} \\
\cmidrule(lr){2-5}\cmidrule(l){6-9}
\textbf{Dataset}
& \shortstack{\textbf{Mean}\\\textbf{Width}}
& \textcolor{ctpurple}{%
    \shortstack{\textbf{\textsc{Coconut}}\\\textbf{\textsc{Tree}}}}
& \textcolor{ctorange}{%
    \shortstack{\textbf{Fixed}\\\textbf{Frontier}}}
& $\boldsymbol{\Delta}$ \textbf{[95\% CI]}
& \shortstack{\textbf{Mean}\\\textbf{Width}}
& \textcolor{ctpurple}{%
    \shortstack{\textbf{\textsc{Coconut}}\\\textbf{\textsc{Tree}}}}
& \textcolor{ctorange}{%
    \shortstack{\textbf{Fixed}\\\textbf{Frontier}}}
& $\boldsymbol{\Delta}$ \textbf{[95\% CI]} \\
\midrule
ProsQA & 2.182 & \textbf{85.80\%} & 83.13\% & \textbf{$+2.67\ [1.78,3.62]$}
       & 1.118 & \textbf{98.00\%} & 97.65\% & \textbf{$+0.35\ [0.03,0.76]$} \\
MultiArith & 2.128 & \textbf{86.67\%} & 83.64\% & \textbf{$+3.03\ [2.05,3.96]$}
       & 1.919 & \textbf{88.45\%} & 85.50\% & \textbf{$+2.95\ [2.02,3.89]$} \\
GSM8K & 3.289 & \textbf{41.65\%} & 40.33\% & \textbf{$+1.32\ [0.76,1.88]$}
       & 3.462 & \textbf{42.15\%} & 40.79\% & \textbf{$+1.36\ [0.93,1.78]$} \\
GSM-Hard & 2.174 & \textbf{9.78\%} & 8.82\% & \textbf{$+0.96\ [0.53,1.42]$}
       & 2.449 & \textbf{9.60\%} & 9.08\% & \textbf{$+0.52\ [0.24,0.81]$} \\
SVAMP & 2.943 & \textbf{42.03\%} & 39.91\% & \textbf{$+2.12\ [1.46,2.67]$}
       & 2.689 & \textbf{52.40\%} & 51.15\% & \textbf{$+1.25\ [0.73,1.72]$} \\
\bottomrule
\end{tabular}%
}
\end{table}

Having established the value of separation, the remaining question is whether width can be
allocated automatically. The exact local rule for \method{} in
\cref{prop:collision-marginal-allocation} does so using only $B_{\max}$;
setting $B_{\max}=8$ throughout yields
$\lambda(8)=8^8/9^9\approx0.043$ without calibration.

\begin{figure}[!htb]
\centering

\begin{minipage}[t]{.36\linewidth}
\vspace{0pt}
\centering

\includegraphics[width=\linewidth,height=3.8cm,keepaspectratio]
  {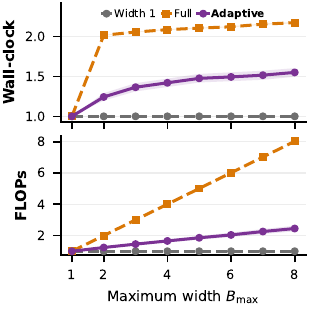}
\caption{\textbf{Resource savings.}
Relative average costs; bands give bootstrap 95\% intervals.}
\label{fig:efficiency-scaling}
\end{minipage}%
\hfill
\begin{minipage}[t]{.61\linewidth}
\vspace{0pt}
\centering

\includegraphics[width=\linewidth,height=3.8cm,keepaspectratio]
  {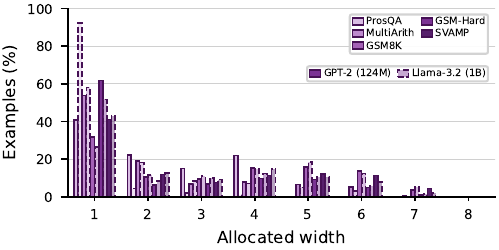}
\caption{\textbf{Adaptive widths.}
Per-example allocations by dataset and backbone.}
\label{fig:width-histogram}
\end{minipage}%
\end{figure}

\Cref{tab:collision-marginal} compares \textcolor{ctpurple}{\method{}} with the compute-matched
\textcolor{ctorange}{fixed-width frontier} at the same realized mean cost, isolating the benefit of
adaptive allocation from that of additional expansions. Sweeping $B_{\max}$
yields monotonically increasing coverage across all ten trajectories
(\cref{fig:adaptive-frontier}); condition-level results and the increasing
mean gain are in
Appendix~\ref{sec:cap-sensitivity}. Together, these
results establish \textbf{\efficiencyquestion}: one common rule adapts width
per example without a dataset- or model-specific operating point
(\cref{fig:width-histogram}) and convincingly outperforms the compute-matched frontier in
all evaluated conditions. \Cref{fig:matched-allocation-coverage} compares \method{}
with four alternative allocation rules. At matched mean path counts
and estimated FLOPs, \method{} achieves higher coverage than all four
alternatives on GSM8K, GSM-Hard, and SVAMP. Coverage is similar across rules on ProsQA and MultiArith, where lower mean path counts leave fewer extra paths to reallocate.

\begin{figure}[!htb]
\centering
\includegraphics[width=\linewidth]
{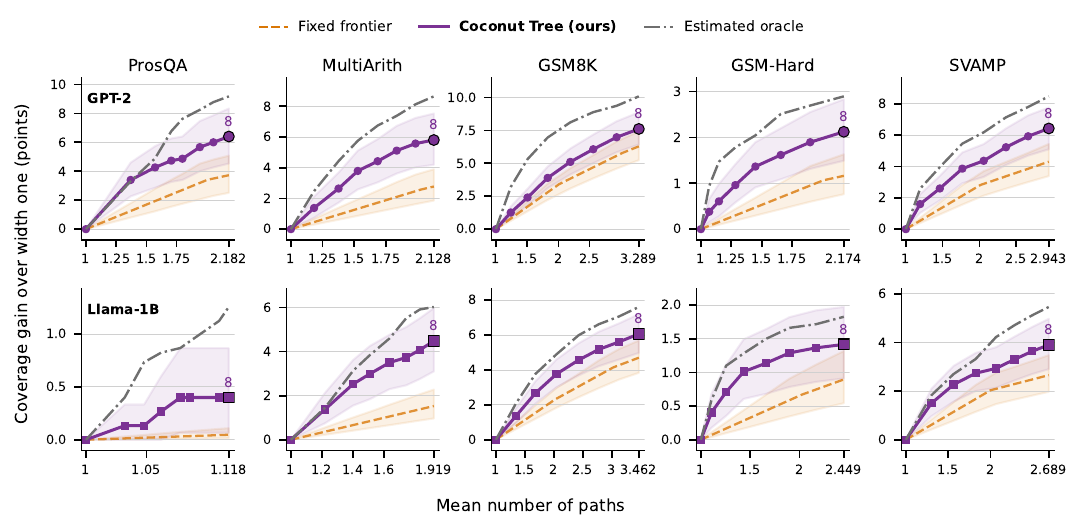}
\caption{\textbf{\efficiencyquestion---Coverage--width frontiers.}
\method{} (purple) and compute-matched fixed width (orange) for
$B_{\max}=1,\ldots,8$; shading gives bootstrap 95\% intervals. The estimated oracle (gray) uses ground-truth answers to approximate the optimal path allocation at the same budget.
\Cref{fig:adaptive-frontier-flops} shows the corresponding comparison at matched mean estimated FLOPs.}
\label{fig:adaptive-frontier}
\end{figure}

Gains over the compute-matched frontier span 0.35--3.03 points. The smallest, 0.35 points on ProsQA, is a near-ceiling
case: deterministic width-one coverage is already 97.6\%, so the rule leaves
92.4\% of examples at width one (mean width 1.118) while still improving
coverage. Across conditions,  width is heterogeneous, with width-one rates spanning 26.4--92.4\% (\cref{fig:width-histogram}),
showing that extra paths are allocated selectively (where justified) rather than
uniformly (\cref{fig:adaptive-frontier}).

\subsection{Additional Validation (Expanded in Appendix~\ref{appendixAblate})}\label{secAdditional}

\paragraph{End-to-end resource savings} \Cref{fig:efficiency-scaling} compares wall-clock time and FLOPs across
$B_{\max}$ for width one, full width $B=B_{\max}$, and adaptive
$B(s)\leq B_{\max}$. This cap-matched resource test complements the
compute-matched coverage comparison above
(Appendix~\ref{sec:wallclock-details}). Due to the heterogeneous nature and width saving (\cref{fig:width-histogram}) of the adaptive rule, the proposed approach (relative to full width) reduces wall-clock time by a
dataset-weighted mean of 27.1\%, estimated dense-model FLOPs by 69.5\%, peak live
CUDA allocation by 70.5\%, and gross board energy by 31.9\%. It is faster in
all evaluated conditions, with latency reductions from 13.6\% to
60.0\%. The score itself adds only 0.36--0.56 ms, and the local stopping calculation averages 3.7\,$\mu$s, providing a substantial speedup over fixed widths.

\begin{wrapfigure}[13]{r}{.44\textwidth}
\centering

\includegraphics[width=\linewidth,height=3.8cm,keepaspectratio]
  {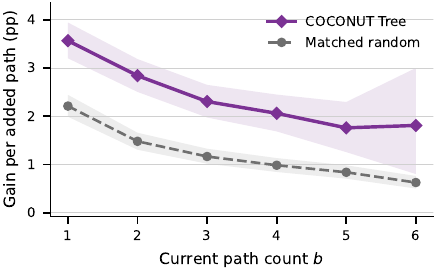}
\caption{\textbf{Fixed-branch score validation.}
Gain per added path at matched budgets. Shading shows pointwise 95\% intervals.}
\label{fig:branch-score-validation}
\end{wrapfigure}
\paragraph{\allocationquestion: Branch-score validation}
At each fixed path count, \method{} gains $0.92$--$1.36$ more
percentage points per added path than matched random allocation
(\cref{fig:branch-score-validation}). Appendix~\ref{sec:branch-score-breakdown}
reports the full comparison and relates the predicted scores to realized gains.

\paragraph{Architectural generality}

Separation generalizes across architectures: separate pass@8 exceeds the equal-compute shared-state control
in all 24 evaluated conditions, with every paired interval excluding zero (\cref{tab:architecture-generality}, left). Allocation (\cref{tab:architecture-generality}, right) transfers strongly to \codi{}: all ten point estimates are positive
and nine intervals exclude zero; Llama ProsQA touches zero under near-ceiling
coverage. \colar{} retains the separation benefit, while adaptive transfer is
mixed: positive on MultiArith, uncertain on SVAMP, and equal on
GSM8K and GSM-Hard. Overall, the additional architectures support both separation and allocation.

\begin{table}[!htb]
\small
\centering
\caption{\textbf{Architectural generality.} Mean improvement $\Delta$ against each method's control; per-dataset results are in
Appendix~\ref{sec:architecture-transfer}.}
\label{tab:architecture-generality}
\begin{tabular*}{\linewidth}{@{\extracolsep{\fill}}llrr@{}}
\toprule
\textbf{Architecture} & \textbf{Backbone} &
\shortstack{\textbf{\separationquestion}\\Separation $\Delta$ [range]} &
\shortstack{\textbf{\allocationquestion}\\Adaptive $\Delta$ [range]} \\
\midrule
\textbf{\coconut{}} & GPT-2 & $\boldsymbol{+5.77}\ [1.79,10.27]$ &
$\boldsymbol{+2.24}\ [0.96,3.03]$ \\
 & Llama-1B & $\boldsymbol{+7.72}\ [2.83,12.13]$ &
$\boldsymbol{+1.37}\ [0.35,2.95]$ \\
\addlinespace[0.1em]
\textbf{\codi{}} & GPT-2 & $\boldsymbol{+5.09}\ [1.54,8.00]$ &
$\boldsymbol{+2.40}\ [0.98,3.51]$ \\
 & Llama-1B & $\boldsymbol{+1.87}\ [0.40,3.94]$ &
$\boldsymbol{+0.81}\ [0.32,1.25]$ \\
\addlinespace[0.1em]
\textbf{\colar{}} & Llama-1B & $\boldsymbol{+9.05}\ [2.17,12.93]$ &
$\boldsymbol{+0.41}\ [-0.19,1.14]$ \\
\bottomrule
\end{tabular*}
\end{table}

\section{Conclusion}

We characterized when a single latent state cannot losslessly emulate an
explicit beam and introduced \method{} to allocate reasoning width per
problem. Our analysis identifies conflation of beams requiring different
future outcomes as an obstruction to lossless emulation, and characterizes
when mode-specific computation has strict value. These results motivate continuing sampled proposals from separate
latent states. To decide how many paths to run for each problem,
\method{} uses probabilities from the first path to estimate the
marginal coverage gain of adding another path. A tight universal bound yields a
stopping rule that exactly optimizes the penalized local coverage surrogate and guarantees the prescribed width cap $B_{\max}$.

Across \coconut{}, \codi{}, and \colar{}, independent continuations improve
pass@$K$ over an equal-compute shared-state control in all 24 evaluated
architecture--backbone--dataset conditions. Adaptive allocation provides
consistent average coverage gains over fixed-width frontiers at matched
mean path count across the evaluated backends. In live \coconut{} inference with $B_{\max}=8$,
adaptive allocation reduces latency by 13.6--60.0\% and estimated dense-model
FLOPs by 50.3--84.1\% relative to always using the full $B_{\max}$ paths.
Together, these results demonstrate the value of preserving distinct latent
continuations and allocating their number according to predicted marginal
benefit, making latent reasoning width a problem-dependent inference decision.

\paragraph{Limitations}
\textbf{Models.} Public latent-reasoning models remain limited to
\coconut{}, \codi{}, and \colar{} checkpoints with GPT-2 or Llama backbones up
to 1B parameters, leaving transfer to larger models untested.
\textbf{Tasks.} All evaluated tasks have verifiable answers. They do not establish transfer to open-ended generation such
as creative writing, where there may be no unique target $Y$ and pass@$K$ does
not directly measure output quality.
\textbf{Rule assumption.} The adaptive rule uses output-token probabilities as a proxy for future-equivalence modes under the self-consistent model of
\cref{prop:self-consistent-coverage}. Although the gains and diagnostics support this proxy empirically, token uncertainty need not reflect useful semantic diversity, and no proxy can recover information already lost by a collapsed state.

\clearpage
\section*{Disclaimer}

This paper was prepared for informational purposes by the Artificial Intelligence Research group of JPMorgan Chase \& Co. and its affiliates (``JP Morgan'') and is not a product of the Research Department of JP Morgan. JP Morgan makes no representation and warranty whatsoever and disclaims all liability, for the completeness, accuracy or reliability of the information contained herein. This document is not intended as investment research or investment advice, or a recommendation, offer or solicitation for the purchase or sale of any security, financial instrument, financial product or service, or to be used in any way for evaluating the merits of participating in any transaction, and shall not constitute a solicitation under any jurisdiction or to any person, if such solicitation under such jurisdiction or to such person would be unlawful.

\textcopyright{} 2026 JPMorgan Chase \& Co. All rights reserved

\section*{Reproducibility Statement}
The supplementary archive includes the source code, normalized evaluation
datasets, and verification records. The included \texttt{README.md} provides the complete setup, checkpoint
downloads, directory structure, and commands for reproducing each experiment. Additional reproducibility details are available in \cref{secReproduce}.

\section*{AI disclosure}
In this work, we used generative AI tools for improving the text, readability, and refining figures in the paper. Additionally, we used AI for critiquing the paper, in an effort to improve clarity and exposition of the final version. Standard coding agents were used to assist in the development, with code verified by the main author. We have reviewed all AI-assisted work, and take responsibility for the final content of this work, including text, claims or artifacts produced with the aid of AI.

\section*{Ethics Statement}
No ethical concerns arise from this work.

\bibliography{bib}
\bibliographystyle{iclr2027_conference}

\clearpage
\appendix

\section*{Appendix}
Appendix~A details the experimental protocol, Appendix~B expands the resource
measurements, Appendix~C validates the allocation rule and its proxies, and
Appendix~D reports architectural transfer.

\section{Experimental and Implementation Details}
\label{sec:implementation-details}

\subsection{Datasets and checkpoints}

We evaluate the complete held-out splits: 500 ProsQA examples, 580 MultiArith
examples, 1,319 GSM8K examples, 1,319 GSM-Hard examples, and 1,000 SVAMP
examples. When presenting results, we assign weight of $1$ to each dataset, except GSM and GSM-Hard, where we assign each a weighting of $0.5$ each to account for the similarity of the two datasets and prevent artificially skewing results towards methods which do well only on GSM8k style problems. ProsQA has a binary answer and explicit reasoning graphs; the four
arithmetic tasks use open greedy numeric decoding. The primary \coconut{}
runs use at most 32 new answer tokens; architecture-transfer adapters preserve
the released models' native decoding formats and budgets.

For GPT-2, ProsQA uses the public epoch-16 checkpoint from
\texttt{bmarti44/coconut-curriculum-checkpoints} at its three-latent curriculum
stage, while all four arithmetic datasets use the released
\texttt{ModalityDance/latent-tts-coconut} math checkpoint with six latent
steps. For Llama-3.2-1B, ProsQA uses
\texttt{connordilgren/llama32-1b-prosqa-coconut}, and all four arithmetic datasets
use the GSM8K-trained
\texttt{connordilgren/llama32-1b-gsm8k-coconut}; both released Llama
checkpoints use six latent steps. The raw Llama state dictionaries are loaded
into the Llama-3.2-1B-Instruct architecture with its tokenizer and three
COCONUT tokens in their training order.

The \codi{} transfer uses the original authors' released inference wrapper and separate
ProsQA- and GSM-trained checkpoints for both GPT-2 and Llama-3.2-1B, with six
latent steps. Each GSM-trained checkpoint is evaluated without retraining on
all four arithmetic datasets. The \colar{} transfer uses the released
\texttt{ModalityDance/latent-tts-colar} 1B Llama checkpoint, its native
\texttt{Thinking speed: 2} prompt, learned latent head, end-marker stopping,
and variable latent horizon. We evaluate it on the four arithmetic datasets
for which it was released. We do not report \colar{} on ProsQA because the
released model and inference interface support arithmetic reasoning rather
than ProsQA's graph-reasoning task; treating a custom cross-task answer adapter
as architectural transfer would confound the comparison.

\subsection{Hyperparameters}

All stochastic path runs use dropout probability 0.1. GPT-2 and \codi{}
activate their native dropout modules. Llama-3.2 has no ordinary
\texttt{nn.Dropout} modules, so its stochastic transitions activate attention
dropout at the same probability; the \colar{} adapter installs the same
probability in its latent transition modules. Deterministic paths and scoring
disable dropout. This applies the same Monte Carlo dropout intervention rather
than introducing a model-specific allocation parameter.

The open-answer proxy and its ablations require no additional stochastic
continuations. One deterministic feature pass records vocabulary-head
statistics at every non-special generated position, using batch size one for
ProsQA and the canonical batch size eight for all four arithmetic datasets. The
main max-$D_2$ proxy selects the position with the largest collision-effective support;
the terminal proxy selects the last position, and the mean proxy averages its
$C_B$ curves across positions. All width rules are evaluated on the same
nested path banks, without using gold answers to choose widths.

We evaluate three stochastic generation seeds (0, 1, and 2) on every example
in every reported model--dataset condition, giving 1,500 ProsQA, 1,740
MultiArith, 3,957 GSM8K, 3,957 GSM-Hard, and 3,000 SVAMP example--seed trials
per applicable checkpoint. To
make every trial deterministic and resumable, the runner initializes its random
state with the sum of the run seed and example index. Reported point estimates
first average paired outcomes over seeds within each example. Confidence
intervals then resample examples as clusters while retaining all three seeds,
so repeated generations of one example are not treated as independent test
observations.

\subsection{Compute matching and uncertainty}

Both ProsQA arms use eight proposal transitions, the same latent horizon, and
the same candidate-scoring rows. They average 181.824 backbone rows per
example for GPT-2 and 198.880 for Llama-1B. All four arithmetic datasets use
the same protocol followed by open decoding. If EOS makes one arm finish first, unused
forward passes pad the shorter arm after its answer is complete. The two arms
therefore have zero paired row mismatches in all ten model--dataset conditions.
For GPT-2/Llama-1B, respectively, MultiArith averages 81.076/88.129 rows and
GSM8K averages 138.287/91.997 rows; GSM-Hard averages 162.622/100.980 rows;
and SVAMP averages 82.899/89.328 rows. The \codi{} GPT-2 conditions average
253.824, 104.257, 107.522, 122.183, and 106.672 rows on ProsQA, MultiArith,
GSM8K, GSM-Hard, and SVAMP; the corresponding \codi{} Llama-1B conditions
average 246.880, 112.000, 113.961, 125.544, and 113.005 rows. The \colar{}
arithmetic conditions average 122.097, 164.983, 292.962, and 107.605 rows. Every reported
architecture-transfer condition has zero paired row mismatches.

Confidence intervals use a paired cluster bootstrap over test examples. Each
resampled cluster retains all three stochastic seeds, and seed-level outcomes
are averaged within the sampled example; this preserves the dependence among
repeated generations and makes the number of test examples, rather than the
number of runs, the inferential sample size. Separate-path intervals use 10,000
replicates with bootstrap seed 0. Collision-marginal intervals use 5,000
replicates with seed 20260731; local widths are retained and the compute-matched
fixed-width frontier is recomputed inside every replicate. The same
paired procedure is applied independently at every value
$B_{\max}=1,\ldots,8$ in the sensitivity sweep. \cref{fig:adaptive-frontier}
shows marginal bands for adaptive-minus-width-one and
frontier-minus-width-one coverage from these replicates; \cref{tab:collision-marginal}
uses the paired interval for their difference.

The pooled branch-score diagnostic evaluates all seven prospective additions per example. Fixed bands have boundaries $10^{-3}$, $10^{-2}$,
$\lambda(8)$, and $10^{-1}$. Its 5,000 bootstrap replicates resample examples
while retaining all widths and stochastic runs from each selected example.
Intervals for the above-minus-below-threshold comparison are recomputed from
the two conditional means within every replicate.

\subsection{Path generation and shared-state control}\label{sec:path-generation}

The implementation extends the released \latenttts{} / \coconut{} code with
branch scoring and a minimal path runner. For each example, it first performs
deterministic width-one latent reasoning. It then draws a bank of $B_{\max}=8$ first latent state--cache pairs using dropout and continues each pair independently through
the full latent horizon. For the equal-compute shared-state control, the runner
restores the same downstream random-number state, makes eight copies of the
first proposal, and continues every copy for the same horizon. The arms use the same number of proposal and continuation steps. They differ in which proposal state--cache pairs initialize the continuations.

Each completed path scores the two ProsQA candidates by sequence log
likelihood or uses open numeric decoding for the arithmetic tasks.
Separation coverage is evaluated on nested stochastic-path prefixes.
For allocation, both adaptive and fixed-width policies instead use the
deterministic first prediction followed by the first $B-1$ independent
stochastic predictions (\cref{alg:adaptive-inference}). These experiments
replay the stored paths, so increasing width never changes an earlier path
or requires further model inference during analysis.

\paragraph{Inference implementation.}
In \cref{alg:adaptive-inference}, \textsc{Initialize} retains the prompt
inputs before the first latent transition. \textsc{CompletePath} applies
the remaining latent transitions and terminal prediction procedure,
returning a task-normalized answer and recorded scores or probabilities
$\mathcal L$. The \texttt{det}/\texttt{stoch} flag controls latent-transition
stochasticity; terminal prediction uses candidate scoring or greedy
decoding in both cases. For the token proxy, $\mathcal I$ excludes positions
whose generated token is a special token. Live inference falls back to all
generated positions if none qualify. Position filtering does not alter
the full-vocabulary distributions $q_{s_0,t}$.

\subsection{Reproducibility}\label{secReproduce}

The supplementary \texttt{README.md} documents the archive layout, CPU
replay, and the prerequisites for regenerating the records.
Our implementation extends the publicly released \latenttts{}
codebase\footnote{\url{https://github.com/ModalityDance/LatentTTS}},
retaining its latent-generation interface and model wrappers while adding the
shared-state control, branch scoring, adaptive width allocation, and experiment
logging used in this work. The implementation is Python/PyTorch based, with
dependencies listed in \texttt{requirements-minimal.txt}.

The supplementary archive includes the normalized evaluation datasets and
verification records. The \texttt{results/} directory contains the three-seed
path banks and proxy features, and \texttt{results/wallclock/raw/} contains the
raw timing and compute records. After installing the analysis dependencies,
run \texttt{./reproduce\_paper.sh} from the extracted \texttt{coconut-tree/}
directory. The script recomputes the coverage sweeps, matched-width frontiers,
paired bootstrap intervals, allocation ablations, and resource summaries on
CPU without model inference. The path records also allow readers to check that
the independent and shared arms used matching backbone row counts.

Regenerating the underlying records requires the model checkpoints and a
CUDA-capable GPU. Each model--dataset group fits on a single 24\,GB-class GPU
and can be resumed independently. The reported runs used NVIDIA A10G devices.

\FloatBarrier
\section{Wall-clock and Resource Measurements}
\label{sec:wallclock-details}

\subsection{Measurement protocol}

We benchmark the two primary \coconut{} backbones on one NVIDIA A10G (23\,GB)
in bfloat16. A fixed pseudorandom sample of 32 test examples from each dataset
is measured three times at every realized width $B=1,\ldots,8$. Before
measurement, every model--width batch shape is warmed once; width--policy
blocks are then randomly ordered to reduce thermal and ordering bias. Each
example is synchronized before and after inference. End-to-end time includes
tokenization, host-to-device transfer, prompt embedding, deterministic latent
reasoning, the open-answer or candidate score, width allocation, and all
selected continuations, but excludes model loading.

Fixed-width runs do not calculate the adaptive proxy. Separate score-enabled
runs measure the method at every realized width; for each cap, the analysis
uses the actually measured record at that example's selected width and adds
the measured stopping-rule CPU time. Thus no latency is interpolated from path
count. Confidence bands resample examples as clusters while retaining all
three timing repetitions. GPU utilization, memory, power, temperature, and
clocks are sampled every 200 ms over each block after a loaded-model idle
baseline. The analytical FLOP counter uses the observed batch, query, and
cache lengths for every forward pass and includes dense attention projections,
QK/AV products, MLPs, and the vocabulary head. It excludes embeddings,
normalization, activations, sampling, and proxy elementwise operations.

\subsection{Endpoint resource telemetry}

\begin{table}[!htb]
\centering
\scriptsize
\caption{\textbf{Live resource use at $B_{\max}=8$.} Values are
dataset-weighted means. Peak memory is live CUDA
allocation above the loaded-model baseline; energy is gross GPU-board energy
estimated from sampled power. Adaptive rows include score and allocation
overhead.}
\label{tab:wallclock-resources}
\setlength{\tabcolsep}{3.2pt}
\begin{tabular}{@{}llrrrrrrr@{}}
\toprule
Backbone & Policy & Mean $B$ & Time (ms) & TFLOPs & Peak MiB & GPU util. & Power (W) & Energy (J) \\
\midrule
GPT-2 & Full width & 8.000 & 170.2 & 0.285 & 293 & 27.8\% & 80.6 & 12.97 \\
      & \textbf{Adaptive} & \textbf{2.668} & \textbf{130.2} & \textbf{0.096} & \textbf{84} & \textbf{20.3\%} & \textbf{74.3} & \textbf{9.44} \\
\addlinespace[0.15em]
Llama-1B & Full width & 8.000 & 414.7 & 2.625 & 347 & 54.4\% & 123.2 & 51.29 \\
         & \textbf{Adaptive} & \textbf{2.156} & \textbf{278.3} & \textbf{0.558} & \textbf{72} & \textbf{45.1\%} & \textbf{110.7} & \textbf{30.31} \\
\bottomrule
\end{tabular}
\end{table}

The deterministic first path is an irreducible latency floor. For
GPT-2, deterministic/extra-branch time is 80.5/89.3 ms at full width and
80.8/48.9 ms adaptively; for Llama-1B it is 187.0/227.2 ms and
187.5/90.4 ms, respectively. Tokenization plus prompt embedding is below
0.5 ms. Against a same-width run without scoring, the proxy adds only
0.56 ms for GPT-2 and 0.36 ms for Llama-1B; local allocation adds
3.7 microseconds. Median per-example timing variation across repetitions is
below 0.8\% for every policy and backbone.

The gross-energy estimate combines shorter execution with lower mean power.
Loaded-model idle power is 56--57 W; subtracting it reduces GPT-2 energy from
3.27 to 2.03 J and Llama-1B energy from 27.86 to 14.59 J. We treat gross
energy as primary because the A10G does not expose a cumulative-energy counter.
GPU core and memory clocks remain fixed at 1710 and 6250 MHz, temperatures stay
between 31 and 37\,$^\circ$C, and the PCIe link remains Gen4 $\times$8, giving
no evidence of thermal throttling. Board-level memory remains near 1.2/3.9 GiB
for GPT-2/Llama because the warmed PyTorch allocator retains reservations;
the live-allocation column in \cref{tab:wallclock-resources} is therefore the
meaningful width-dependent memory measure.

\subsection{Per-dataset scaling}

\begin{figure}[!htb]
\centering
\includegraphics[width=\linewidth]{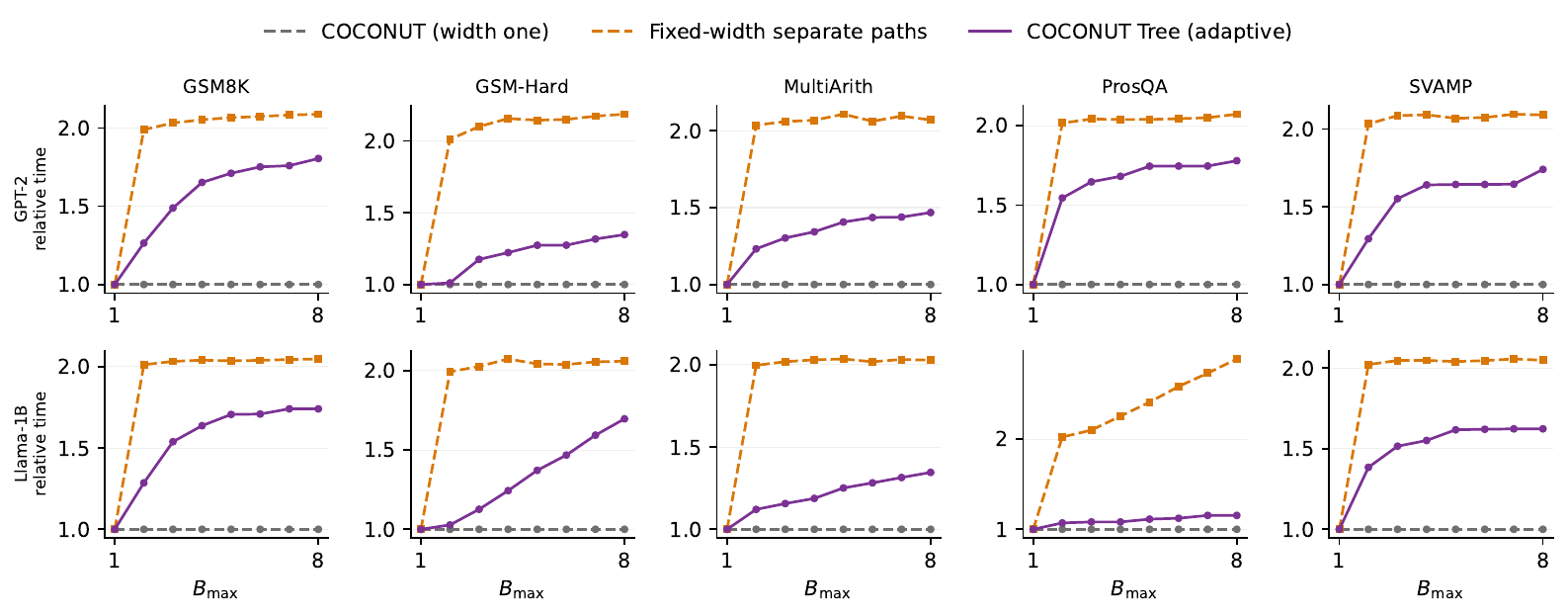}
\caption{\textbf{Per-dataset wall-clock scaling.} Rows give GPT-2 and
Llama-1B; columns give the five datasets. Each condition is normalized by its
own width-one time. Full fixed width is orange, \method{} is purple, and the
width-one reference is gray.}
\label{fig:wallclock-by-dataset}
\end{figure}

\begin{figure}[!htb]
\centering
\includegraphics[width=\linewidth]{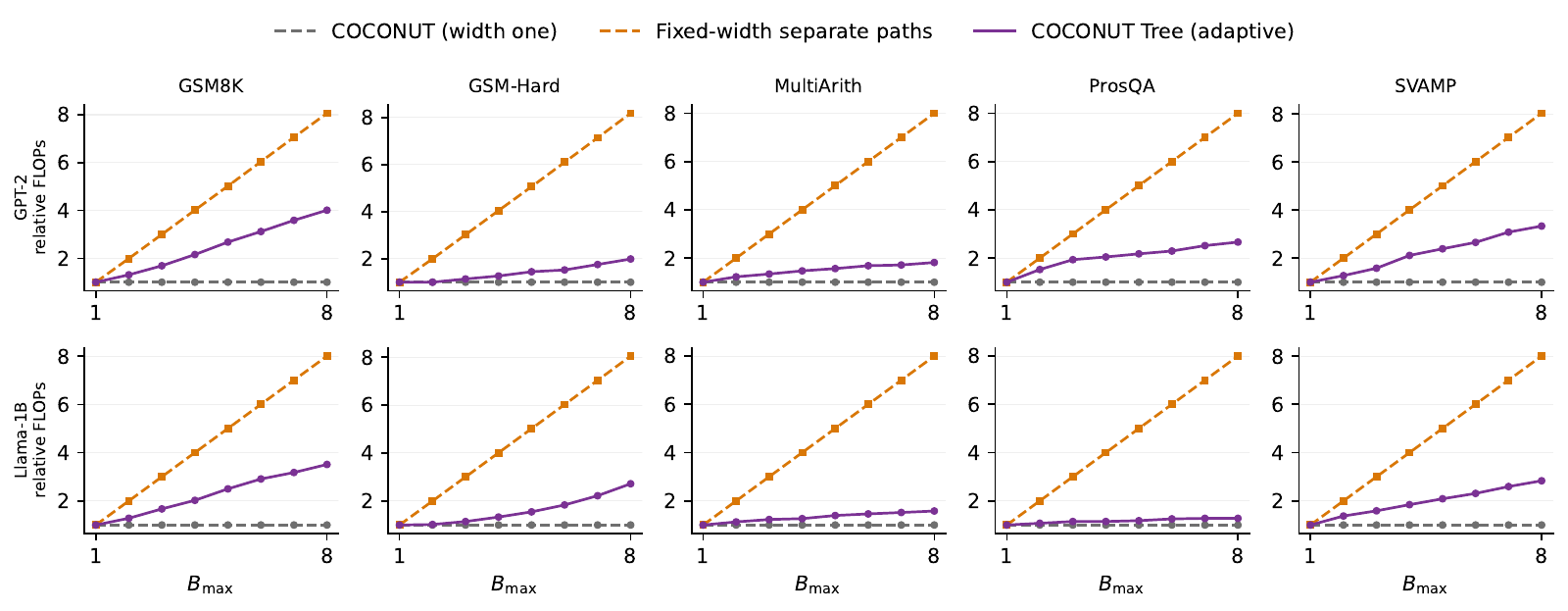}
\caption{\textbf{Per-dataset dense-model FLOP scaling.} The full-width policy
grows linearly with $B_{\max}$, while the adaptive slope follows the
heterogeneous realized widths. FLOPs use measured forward shapes and the
analytical definition in this subsection.}
\label{fig:flops-by-dataset}
\end{figure}

Across individual conditions at $B_{\max}=8$, adaptive reductions range from
13.6--60.0\% in wall-clock time, 50.3--84.1\% in dense-model FLOPs,
53.9--83.6\% in peak live allocation, and 15.4--68.1\% in gross energy.
The benefit is therefore not driven by a single dataset or backbone, but is consistent across configurations.

\paragraph{Measurement Limitation}
\textbf{Hardware-dependent latency} Live measurements use one NVIDIA A10G and
the implementation's batched branch execution. Different accelerators,
serving batch sizes, and concurrent workloads can change wall-clock speedups
even when model FLOPs are unchanged. Board energy is estimated from sampled
power rather than a hardware cumulative-energy counter. The FLOP and live
allocation reductions are therefore more hardware-stable than the precise
latency and energy values.

\FloatBarrier
\section{Allocation Diagnostics and Ablations}\label{appendixAblate}

\subsection{Cap sensitivity}
\label{sec:cap-sensitivity}

\begin{figure}[!htb]
\centering
\includegraphics[width=.76\linewidth]{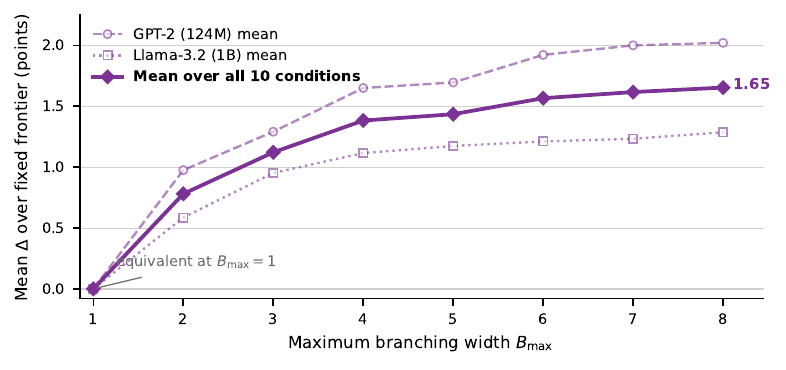}
\caption{\textbf{Adaptive advantage increases with the available cap.}
$\Delta$ is \method{} coverage minus the compute-matched fixed-width frontier,
averaged equally over the five datasets within each backbone. The bold purple
curve averages all ten model--dataset conditions. At $B_{\max}=1$, both
policies are exactly width one and $\Delta=0$ by construction. Increasing the
cap permits more heterogeneous per-example allocations, and the mean advantage
grows monotonically over the evaluated range.}
\label{fig:average-gain-by-cap}
\end{figure}

\cref{tab:cap-sensitivity} reports the complete local sweeps used in
\cref{fig:adaptive-frontier}, while
\cref{fig:average-gain-by-cap} summarizes how their advantage changes
with the cap. Each row
changes only $B_{\max}$; the threshold is always set analytically as
$\lambda(B_{\max})=B_{\max}^{B_{\max}}/(B_{\max}+1)^{B_{\max}+1}$, and the
same setting is applied to every model and dataset. The comparator is the
compute-matched fixed-width frontier: the upper boundary of the convex hull of
the fixed-width operating points $B\in\{1,\ldots,8\}$. At noninteger mean widths,
linear interpolation between fixed-width points matches aggregate compute
exactly. The frontier is recomputed at the realized mean width inside each
bootstrap replicate. Within each model block, bold marks the better coverage
between \method{} and its compute-matched fixed-width frontier; ties are both
bolded.

The aggregate gain rises from exactly zero at $B_{\max}=1$ to 0.78 points at
$B_{\max}=2$, 1.12 at $B_{\max}=3$, 1.38 at $B_{\max}=4$, and 1.65 at
$B_{\max}=8$. At the largest cap, the corresponding backbone-specific means
are 2.02 points for GPT-2 and 1.29 for Llama-1B. This descriptive trend does
not require every individual condition to improve at every step; rather, a
larger ceiling gives the local rule more scope to vary width across examples,
while the matched fixed-width comparator remains input-agnostic. The full
condition-level results and intervals are retained in
\cref{tab:cap-sensitivity}.

\begin{table}[!htb]
\centering
\tiny
\caption{\textbf{\method{} sensitivity to the sole hyperparameter across both
backbones.} Coverage and adaptive-minus-fixed-frontier difference ($\Delta$),
in percentage points, for every cap. The threshold is derived analytically rather than fitted. Within each backbone, the higher of ours and the compute-matched
fixed frontier is bold; ties are both bold.}
\label{tab:cap-sensitivity}
\setlength{\tabcolsep}{1.8pt}
\resizebox{\textwidth}{!}{%
\begin{tabular}{llrrrrlrrrrl}
\toprule
& & & \multicolumn{4}{c}{\textit{GPT-2 (124M)}} &
\multicolumn{4}{c}{\textit{Llama-3.2 (1B)}} \\
\cmidrule(lr){4-7}\cmidrule(lr){8-11}
Dataset & $B_{\max}$ & $\lambda$ & Mean $B$ &
\textcolor{ctpurple}{Ours} & \textcolor{ctorange}{Fixed} & $\Delta$ [95\% CI] &
Mean $B$ & \textcolor{ctpurple}{Ours} & \textcolor{ctorange}{Fixed} &
$\Delta$ [95\% CI] \\
\midrule
ProsQA & 1 & .250000 & 1.000 & \textbf{79.40} & \textbf{79.40} & $+0.00\ [+0.00,+0.00]$ & 1.000 & \textbf{97.60} & \textbf{97.60} & $+0.00\ [+0.00,+0.00]$ \\
 & 2 & .148148 & 1.370 & \textbf{82.80} & 80.66 & $+2.14\ [+1.47,+2.86]$ & 1.032 & \textbf{97.73} & 97.61 & $+0.12\ [-0.01,+0.31]$ \\
 & 3 & .105469 & 1.572 & \textbf{83.67} & 81.34 & $+2.32\ [+1.56,+3.13]$ & 1.048 & \textbf{97.73} & 97.62 & $+0.11\ [-0.02,+0.30]$ \\
 & 4 & .081920 & 1.706 & \textbf{84.13} & 81.80 & $+2.33\ [+1.56,+3.17]$ & 1.062 & \textbf{97.87} & 97.62 & $+0.24\ [-0.01,+0.56]$ \\
 & 5 & .066980 & 1.798 & \textbf{84.27} & 82.11 & $+2.15\ [+1.41,+2.97]$ & 1.078 & \textbf{98.00} & 97.63 & $+0.37\ [+0.04,+0.79]$ \\
 & 6 & .056653 & 1.942 & \textbf{85.07} & 82.60 & $+2.46\ [+1.62,+3.41]$ & 1.086 & \textbf{98.00} & 97.63 & $+0.37\ [+0.04,+0.78]$ \\
 & 7 & .049087 & 2.054 & \textbf{85.40} & 82.90 & $+2.50\ [+1.63,+3.46]$ & 1.110 & \textbf{98.00} & 97.64 & $+0.36\ [+0.03,+0.76]$ \\
 & 8 & .043305 & 2.182 & \textbf{85.80} & 83.13 & $+2.67\ [+1.78,+3.62]$ & 1.118 & \textbf{98.00} & 97.65 & $+0.35\ [+0.03,+0.76]$ \\
\midrule
MultiArith & 1 & .250000 & 1.000 & \textbf{80.86} & \textbf{80.86} & $+0.00\ [+0.00,+0.00]$ & 1.000 & \textbf{83.97} & \textbf{83.97} & $+0.00\ [+0.00,+0.00]$ \\
 & 2 & .148148 & 1.183 & \textbf{82.24} & 81.32 & $+0.92\ [+0.36,+1.49]$ & 1.219 & \textbf{85.34} & 84.33 & $+1.01\ [+0.49,+1.59]$ \\
 & 3 & .105469 & 1.376 & \textbf{83.51} & 81.81 & $+1.69\ [+0.99,+2.42]$ & 1.400 & \textbf{86.49} & 84.63 & $+1.86\ [+1.11,+2.66]$ \\
 & 4 & .081920 & 1.528 & \textbf{84.66} & 82.20 & $+2.46\ [+1.61,+3.32]$ & 1.507 & \textbf{86.95} & 84.81 & $+2.14\ [+1.30,+3.02]$ \\
 & 5 & .066980 & 1.684 & \textbf{85.29} & 82.59 & $+2.69\ [+1.78,+3.61]$ & 1.634 & \textbf{87.47} & 85.02 & $+2.45\ [+1.61,+3.31]$ \\
 & 6 & .056653 & 1.834 & \textbf{85.98} & 82.97 & $+3.00\ [+2.01,+4.00]$ & 1.741 & \textbf{87.70} & 85.20 & $+2.50\ [+1.64,+3.36]$ \\
 & 7 & .049087 & 1.983 & \textbf{86.44} & 83.35 & $+3.09\ [+2.09,+4.06]$ & 1.829 & \textbf{88.05} & 85.35 & $+2.70\ [+1.81,+3.57]$ \\
 & 8 & .043305 & 2.128 & \textbf{86.67} & 83.64 & $+3.03\ [+2.05,+3.96]$ & 1.919 & \textbf{88.45} & 85.50 & $+2.95\ [+2.02,+3.89]$ \\
\midrule
GSM8K & 1 & .250000 & 1.000 & \textbf{34.04} & \textbf{34.04} & $+0.00\ [+0.00,+0.00]$ & 1.000 & \textbf{36.09} & \textbf{36.09} & $+0.00\ [+0.00,+0.00]$ \\
 & 2 & .148148 & 1.239 & \textbf{35.30} & 34.85 & $+0.45\ [+0.12,+0.81]$ & 1.346 & \textbf{37.45} & 36.88 & $+0.58\ [+0.29,+0.88]$ \\
 & 3 & .105469 & 1.506 & \textbf{36.44} & 35.76 & $+0.69\ [+0.25,+1.12]$ & 1.683 & \textbf{38.77} & 37.64 & $+1.13\ [+0.74,+1.53]$ \\
 & 4 & .081920 & 1.829 & \textbf{37.93} & 36.85 & $+1.08\ [+0.59,+1.58]$ & 2.043 & \textbf{39.85} & 38.44 & $+1.41\ [+0.95,+1.87]$ \\
 & 5 & .066980 & 2.192 & \textbf{39.15} & 37.88 & $+1.27\ [+0.74,+1.82]$ & 2.428 & \textbf{40.66} & 39.15 & $+1.51\ [+1.08,+1.97]$ \\
 & 6 & .056653 & 2.559 & \textbf{40.11} & 38.74 & $+1.37\ [+0.82,+1.90]$ & 2.774 & \textbf{41.27} & 39.79 & $+1.48\ [+1.04,+1.93]$ \\
 & 7 & .049087 & 2.933 & \textbf{41.02} & 39.62 & $+1.40\ [+0.79,+1.98]$ & 3.123 & \textbf{41.70} & 40.36 & $+1.34\ [+0.90,+1.77]$ \\
 & 8 & .043305 & 3.289 & \textbf{41.65} & 40.33 & $+1.32\ [+0.76,+1.88]$ & 3.462 & \textbf{42.15} & 40.79 & $+1.36\ [+0.93,+1.78]$ \\
\midrule
GSM-Hard & 1 & .250000 & 1.000 & \textbf{7.66} & \textbf{7.66} & $+0.00\ [+0.00,+0.00]$ & 1.000 & \textbf{8.19} & \textbf{8.19} & $+0.00\ [+0.00,+0.00]$ \\
 & 2 & .148148 & 1.068 & \textbf{8.04} & 7.73 & $+0.31\ [+0.09,+0.57]$ & 1.108 & \textbf{8.59} & 8.26 & $+0.33\ [+0.14,+0.57]$ \\
 & 3 & .105469 & 1.149 & \textbf{8.26} & 7.82 & $+0.45\ [+0.17,+0.78]$ & 1.255 & \textbf{8.90} & 8.36 & $+0.54\ [+0.25,+0.87]$ \\
 & 4 & .081920 & 1.284 & \textbf{8.62} & 7.96 & $+0.66\ [+0.34,+1.04]$ & 1.434 & \textbf{9.20} & 8.47 & $+0.73\ [+0.40,+1.09]$ \\
 & 5 & .066980 & 1.448 & \textbf{9.02} & 8.13 & $+0.89\ [+0.53,+1.30]$ & 1.661 & \textbf{9.33} & 8.62 & $+0.70\ [+0.39,+1.05]$ \\
 & 6 & .056653 & 1.657 & \textbf{9.27} & 8.35 & $+0.92\ [+0.51,+1.38]$ & 1.898 & \textbf{9.48} & 8.78 & $+0.70\ [+0.37,+1.04]$ \\
 & 7 & .049087 & 1.898 & \textbf{9.55} & 8.61 & $+0.94\ [+0.53,+1.39]$ & 2.168 & \textbf{9.55} & 8.93 & $+0.62\ [+0.30,+0.94]$ \\
 & 8 & .043305 & 2.174 & \textbf{9.78} & 8.82 & $+0.96\ [+0.53,+1.42]$ & 2.449 & \textbf{9.60} & 9.08 & $+0.52\ [+0.24,+0.81]$ \\
\midrule
SVAMP & 1 & .250000 & 1.000 & \textbf{35.60} & \textbf{35.60} & $+0.00\ [+0.00,+0.00]$ & 1.000 & \textbf{48.50} & \textbf{48.50} & $+0.00\ [+0.00,+0.00]$ \\
 & 2 & .148148 & 1.194 & \textbf{37.20} & 36.14 & $+1.06\ [+0.61,+1.54]$ & 1.303 & \textbf{50.00} & 49.12 & $+0.88\ [+0.52,+1.30]$ \\
 & 3 & .105469 & 1.462 & \textbf{38.20} & 36.89 & $+1.31\ [+0.79,+1.83]$ & 1.564 & \textbf{50.77} & 49.65 & $+1.12\ [+0.70,+1.58]$ \\
 & 4 & .081920 & 1.768 & \textbf{39.47} & 37.75 & $+1.72\ [+1.16,+2.30]$ & 1.825 & \textbf{51.23} & 50.18 & $+1.06\ [+0.68,+1.48]$ \\
 & 5 & .066980 & 2.058 & \textbf{39.97} & 38.49 & $+1.47\ [+0.90,+2.06]$ & 2.066 & \textbf{51.43} & 50.59 & $+0.84\ [+0.46,+1.24]$ \\
 & 6 & .056653 & 2.361 & \textbf{40.83} & 38.98 & $+1.86\ [+1.24,+2.45]$ & 2.283 & \textbf{51.80} & 50.79 & $+1.01\ [+0.59,+1.42]$ \\
 & 7 & .049087 & 2.662 & \textbf{41.53} & 39.46 & $+2.07\ [+1.41,+2.66]$ & 2.493 & \textbf{52.13} & 50.98 & $+1.16\ [+0.70,+1.60]$ \\
 & 8 & .043305 & 2.943 & \textbf{42.03} & 39.91 & $+2.12\ [+1.46,+2.67]$ & 2.689 & \textbf{52.40} & 51.15 & $+1.25\ [+0.73,+1.72]$ \\
\bottomrule
\end{tabular}
}
\end{table}

\FloatBarrier
\subsection[Branch-score validation]{Branch-score validation}
\label{sec:branch-score-breakdown}

\paragraph{Fixed path counts.}
For each example and current path count $b$, we measure the realized gain
$\operatorname{pass@}(b+1)-\operatorname{pass@}b$ on the same nested path
prefixes, averaging over three generation seeds. \method{} assigns another
path when $g_s(b)>\lambda(8)$. The matched random baseline assigns the same
number of paths uniformly within each dataset--backbone condition. We
compute its expected gain and pool both policies over allocated paths.
\Cref{fig:branch-score-validation} shows that \method{} gains more per
added path at every $b$ shown, with pointwise paired 95\% intervals for the
differences above zero. Holding $b$ fixed separates this allocation benefit
from the decline in marginal gains as more paths are added. The $b=7$
comparison is based on four selected examples (paired difference $7.45$
percentage points, 95\% interval $[-1.10,32.27]$).

\begin{figure}[!htbp]
\centering
\includegraphics[width=\linewidth]{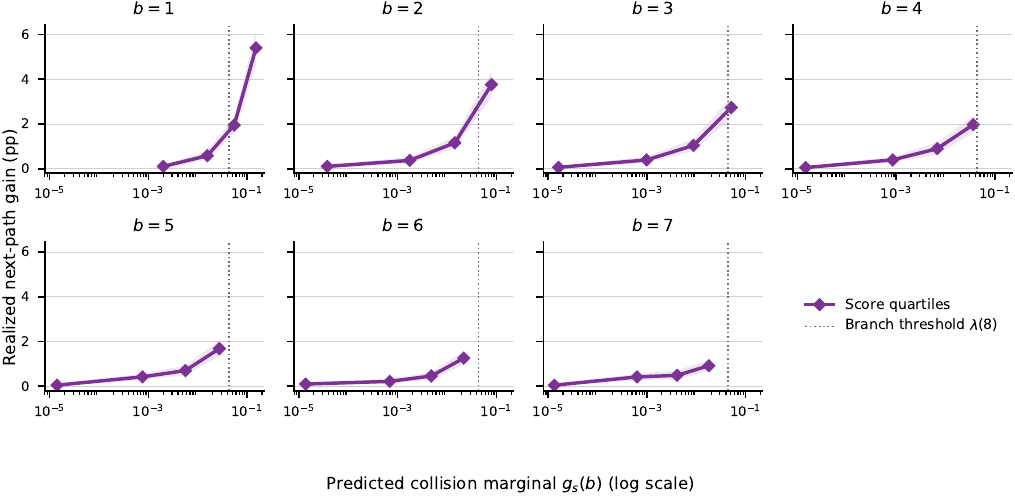}
\caption{\textbf{Predicted and realized gains at fixed path counts.}
Each panel fixes $b$. The four points represent score quartiles formed within
each dataset and backbone. Shading shows pointwise 95\% bootstrap intervals.
The dotted line marks $\lambda(8)$.}
\label{fig:branch-score-fixed-marginals}
\end{figure}

\paragraph{Predicted and realized gains.}
\Cref{fig:branch-score-fixed-marginals} forms score quartiles separately
within each $b$, dataset, and backbone. We plot the geometric mean of
condition-level mean scores against the equally weighted mean realized
gain. The mean gain increases across quartiles at each fixed $b$.
Both fixed-count analyses use 10,000 bootstrap replicates (seed 20261110)
that resample examples within conditions and retain all widths and seeds.
The random budget is rematched in each replicate. Quartile membership
is held fixed for the score analysis.

\begin{figure}[!htbp]
\centering
\includegraphics[width=0.47\linewidth]{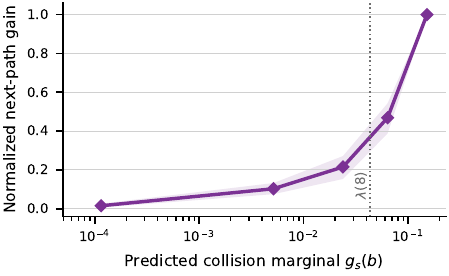}
\caption{\textbf{Pooled score validation.}
Mean normalized next-path gain across conditions, pooling branch indices.
Shading shows 95\% bootstrap intervals over conditions. The dotted line
marks $\lambda(8)$.}
\label{fig:branch-score-validation-pooled}
\end{figure}

\begin{figure}[!htbp]
\centering
\includegraphics[width=\linewidth]
  {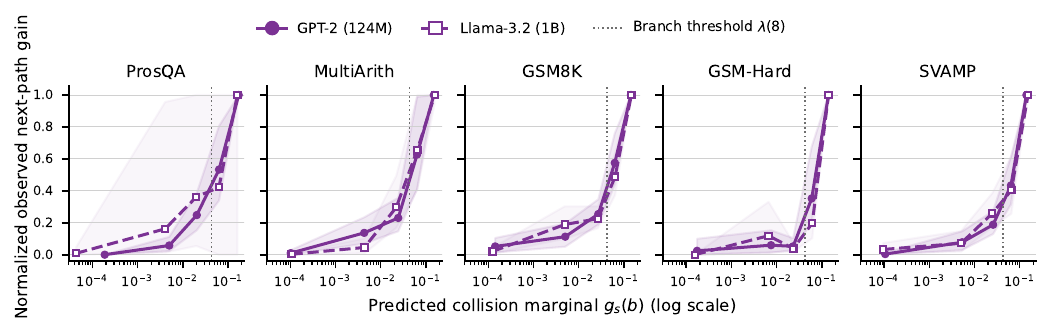}
\caption{\textbf{Per-condition branch-score validation.}
Points show realized marginal expansion gains within five score bands computed
before expansion; shading gives example-cluster bootstrap 95\% intervals.
Solid circles denote GPT-2 and dashed open squares denote Llama-1B. The dotted
line marks the derived threshold $\lambda(8)$.}
\label{fig:branch-score-validation-breakdown}
\end{figure}

\paragraph{Pooled score bands.}
\Cref{fig:branch-score-validation-pooled,fig:branch-score-validation-breakdown}
pool all seven branch indices into five score bands. Each condition is
normalized by its largest observed band gain. The highest-score band has
the largest point estimate in every condition. Above-threshold mean gains
range from $0.98$ to $5.41$ percentage points per added path across
conditions, compared with $0.12$ to $0.90$ below threshold.

\FloatBarrier

\subsection{Allocation-rule ablations}
\label{sec:allocation-ablations}

To ensure the adaptive advantage is not a generic consequence of mapping any information number directly to width, we perform ablations on the chosen stopping criterion. We compare the proposed marginal rule with three direct information-number baselines: $D_1$, $D_2$, and $D_\infty$.

For a discrete distribution $r=(r_i)_i$, let
\begin{equation}
 D_1(r)=\exp\!\left(-\sum_i r_i\log r_i\right),\qquad
 D_2(r)=\frac{1}{\sum_i r_i^2},\qquad
 D_\infty(r)=\frac{1}{\max_i r_i}.
\end{equation}

Here, $D_1$ is the Shannon effective support. The three uncalibrated
support baselines use
\[
B(s)=\min\{B_{\max},\lfloor D_\alpha(\hat p_s)+1/2\rfloor\},
\qquad \alpha\in\{1,2,\infty\}.
\]

All methods share $B_{\max}=8$. The uncalibrated rules round the effective
support to the nearest feasible integer and can have different mean widths.
\Cref{tab:parameter-free-rules} reports the gain over the fixed-width frontier
at each rule's own mean width. The Simple Entropy column uses the direct
Shannon-entropy rule defined below, calibrated to the mean width of
\method{}.

Among the three uncalibrated support baselines and the proposed rule,
\method{} has the largest point-estimated gain in all six settings. On
both GSM8K backbones, the paired intervals for the three uncalibrated
baselines include zero, while the intervals for \method{} lie above zero.

\begin{table}[!htbp]
\centering
\scriptsize
\caption{\textbf{Allocation baselines under a common cap.} Each
cell gives the coverage gain over the fixed-width frontier at that rule's
mean width, in percentage points, with a paired 95\% interval and mean
width in parentheses. Matched Shannon $H$ matches the
proposed rule's mean width in expectation. The EDEN mapping uses its own
mean width at $B_{\max}=8$. Bold marks the highest point estimate in each
row. The purple header marks the proposed marginal rule.}
\label{tab:parameter-free-rules}
\setlength{\tabcolsep}{2.5pt}
\resizebox{\linewidth}{!}{%
\begin{tabular}{@{}lrrrrrr@{}}
\toprule
Dataset & \textcolor{ctpurple}{\textbf{Marginal rule (ours)}} &
$\operatorname{round}(D_\infty)$ & $\operatorname{round}(D_2)$ &
$\operatorname{round}(D_1)$ &
\shortstack{Matched\\Shannon $H$} &
EDEN mapping \\
\midrule
\multicolumn{7}{l}{\textit{GPT-2 (124M)}} \\
ProsQA & \shortstack{$+2.67\ [1.78,3.62]$\\$(2.182)$} &
\shortstack{$+2.12\ [1.28,3.00]$\\$(1.160)$} &
\shortstack{$+2.15\ [1.45,2.89]$\\$(1.328)$} &
\shortstack{$+2.00\ [1.37,2.67]$\\$(1.412)$} &
\shortstack{$+2.74\ [1.81,3.66]$\\$(2.182)$} &
\shortstack{$\boldsymbol{+2.86}\ [2.03,3.74]$\\$(3.484)$} \\
MultiArith & \shortstack{$\boldsymbol{+3.03}\ [2.05,3.96]$\\$(2.128)$} &
\shortstack{$+2.39\ [1.47,3.34]$\\$(1.462)$} &
\shortstack{$+2.94\ [1.91,3.97]$\\$(1.859)$} &
\shortstack{$+2.77\ [1.85,3.65]$\\$(2.257)$} &
\shortstack{$+2.91\ [1.99,4.00]$\\$(2.128)$} &
\shortstack{$+0.05\ [-0.13,0.32]$\\$(1.047)$} \\
GSM8K & \shortstack{$\boldsymbol{+1.32}\ [0.76,1.88]$\\$(3.289)$} &
\shortstack{$-0.38\ [-1.07,0.26]$\\$(3.469)$} &
\shortstack{$-0.31\ [-1.03,0.34]$\\$(4.635)$} &
\shortstack{$+0.44\ [-0.13,0.98]$\\$(5.362)$} &
\shortstack{$+0.24\ [-0.38,0.73]$\\$(3.289)$} &
\shortstack{$-0.45\ [-0.80,-0.11]$\\$(1.447)$} \\
\midrule
\multicolumn{7}{l}{\textit{Llama-3.2 (1B)}} \\
ProsQA & \shortstack{$+0.35\ [0.03,0.76]$\\$(1.118)$} &
\shortstack{$+0.06\ [-0.00,0.20]$\\$(1.008)$} &
\shortstack{$+0.12\ [-0.01,0.32]$\\$(1.022)$} &
\shortstack{$+0.12\ [-0.01,0.31]$\\$(1.038)$} &
\shortstack{$+0.49\ [0.11,0.98]$\\$(1.118)$} &
\shortstack{$\boldsymbol{+0.70}\ [0.11,1.38]$\\$(1.250)$} \\
MultiArith & \shortstack{$\boldsymbol{+2.95}\ [2.02,3.89]$\\$(1.919)$} &
\shortstack{$+1.00\ [0.49,1.57]$\\$(1.191)$} &
\shortstack{$+1.87\ [1.13,2.64]$\\$(1.397)$} &
\shortstack{$+2.23\ [1.84,3.59]$\\$(1.698)$} &
\shortstack{$+2.78\ [1.84,3.59]$\\$(1.919)$} &
\shortstack{$0.00\ [-0.01,0.00]$\\$(1.002)$} \\
GSM8K & \shortstack{$\boldsymbol{+1.36}\ [0.93,1.78]$\\$(3.462)$} &
\shortstack{$+0.00\ [-0.48,0.47]$\\$(2.766)$} &
\shortstack{$+0.34\ [-0.18,0.78]$\\$(3.813)$} &
\shortstack{$+0.16\ [-0.34,0.62]$\\$(4.585)$} &
\shortstack{$+0.48\ [0.01,0.82]$\\$(3.462)$} &
\shortstack{$-0.22\ [-0.38,-0.05]$\\$(1.186)$} \\
\bottomrule
\end{tabular}%
}
\end{table}

\paragraph{Allocation rules at matched budgets}
We compare \method{} with a direct Shannon-entropy rule and budget-matched
versions of the three rounded effective-support rules in
\cref{tab:parameter-free-rules}. All rules use the same probability proxy
$\hat p_s$ and stored paths. For each $\alpha\in\{1,2,\infty\}$, we allocate
\[
B_\alpha(s;a)=\min\!\left\{B_{\max},\,
1+\left\lfloor a\bigl(D_\alpha(\hat p_s)-1\bigr)+\tfrac12\right\rfloor
\right\},\qquad a\geq0.
\]
Setting $a=1$ recovers the original rounded rule. The direct entropy rule
instead allocates
\[
B_{\mathrm{ent}}(s;a)=\min\{B_{\max},\,1+\lfloor a H(\hat p_s)\rfloor\},
\qquad H(\hat p_s)=-\sum_i \hat p_s(i)\log\hat p_s(i).
\]
The two entropy-based rules scale different quantities, $H$ directly and
$D_1-1=\exp(H)-1$. For each baseline, model--dataset pair, and cap, we
choose $a$ to match the mean width of \method{}. If the target lies
between attainable means, we mix the allocations on either side of the
breakpoint to match it exactly in expectation. 

We also adapt EDEN's published entropy mapping~\citep{evans2026eden} to
allocate complete paths. Using the same probability proxy $\hat p_s$ and
stored paths, we set
\[
B_{\mathrm{EDEN}}(s)=\max\!\left\{1,\left\lfloor
B_{\max}\frac{H(\hat p_s)}{\log V}\right\rfloor\right\},
\]
where $V$ is the output vocabulary size on open-answer tasks and the
number of answer candidates on ProsQA. The cap fixes the coefficient,
so the mapping can yield different mean budgets from \method{} at the same cap.

\begin{figure}[!htbp]
\centering
\textbf{(a) Mean path count}\par\smallskip
\includegraphics[width=\linewidth]{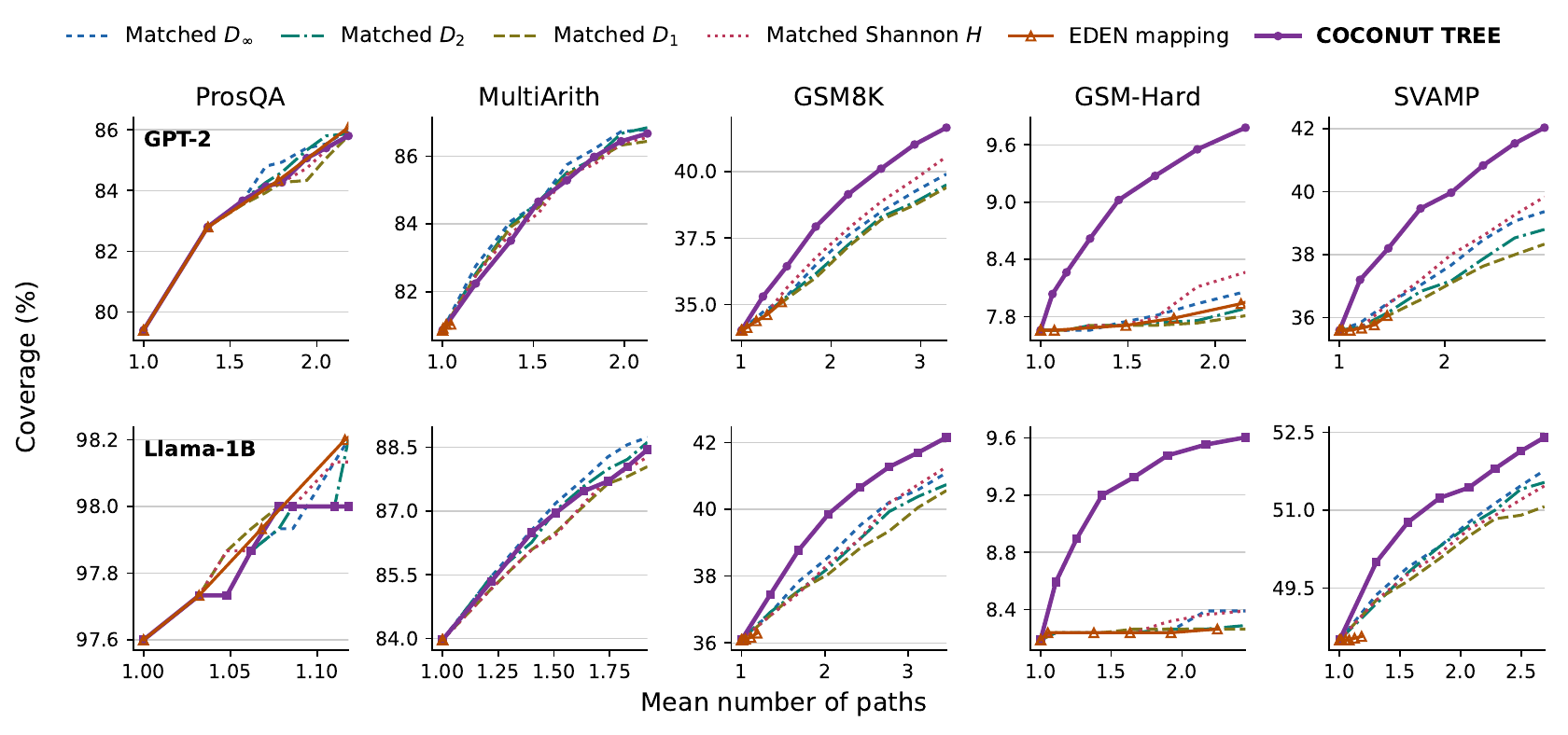}
\par\medskip
\textbf{(b) Mean estimated FLOPs}\par\smallskip
\includegraphics[width=\linewidth]{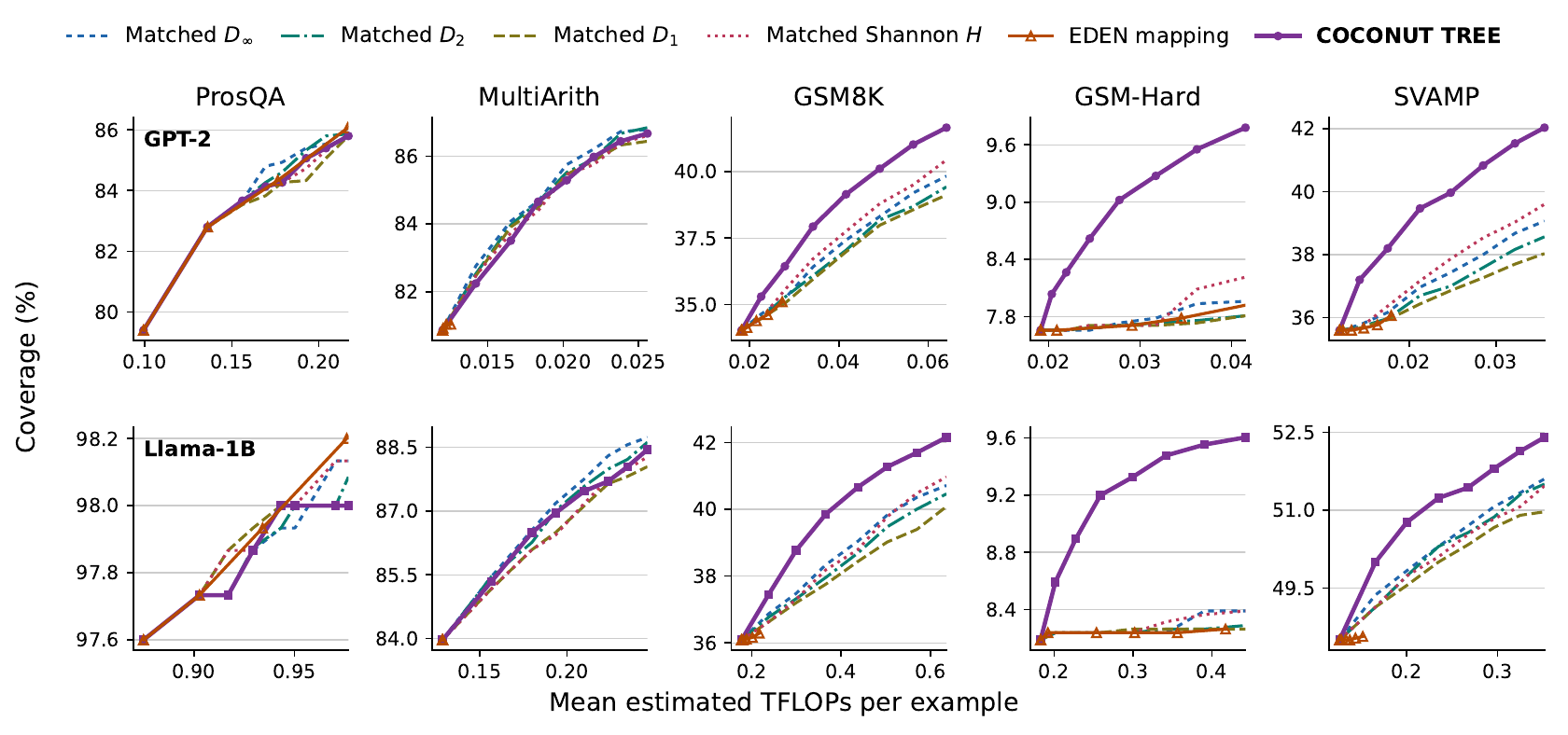}
\caption{\textbf{Coverage of adaptive allocation rules across budgets.}
The curves use caps $B_{\max}=1,\ldots,8$. At each cap, the four
calibrated baselines match \method{}'s mean path count in (a) and mean
estimated FLOPs in (b), in expectation. EDEN triangles mark realized
budgets within the range reached by \method{}. Where the EDEN curve
extends to the right edge between markers, the endpoint interpolates
between adjacent cap settings.
See \cref{sec:flops-matched-coverage} for FLOP estimation and matching.}
\label{fig:matched-allocation-coverage}
\end{figure}

\Cref{fig:matched-allocation-coverage} compares coverage across the cap
sweep under both budget measures. At mean widths close to one, most
examples receive only the shared deterministic first path, leaving little
room for a coverage difference. On GSM8K, GSM-Hard, and SVAMP, \method{}
achieves higher coverage than all four baselines on
both backbones at every tested cap above one, with the corresponding pointwise paired 95\% intervals for the differences above zero.

\subsection{Mode-distribution proxy ablation}

\cref{tab:semantic-proxies} isolates the distribution supplied to the marginal rule. On ProsQA, task-valid answer candidates provide a direct
semantic distribution. We compare it with vocabulary distributions at the
terminal generated position, averaged along the greedily generated continuation, or
at the position with largest collision-effective support $D_2$. The open-answer tasks do
not have an enumerable task-valid candidate set, so only vocabulary proxies
are available.

We also test a position-free marginal envelope. For every prospective branch,
it uses
\begin{equation}
\widetilde g_s(B)=\max_t\sum_v q_{s,t}(v)^2
\bigl(1-q_{s,t}(v)\bigr)^B.
 \label{eq:max-position-marginal}
\end{equation}
The rule continues while $\widetilde g_s(B)>\lambda(B_{\max})$. Each position's
marginal is nonincreasing in $B$ and satisfies
\cref{eq:universal-collision-bound}; therefore their maximum is also
nonincreasing, obeys the same bound, and retains the universal cap. This is the
most direct extension of the stopping argument to multiple generated positions,
and requires no additional model pass.

Answer candidates are strongest on GPT-2 ProsQA and tied with the max-$D_2$
token proxy on the near-ceiling Llama model. For open-answer tasks, max-$D_2$
is the main operational proxy because it selects one distribution by the
collision quantity already used in the theory. Terminal, max-$D_2$, and
max-marginal rules are effectively tied on MultiArith for both backbones. On
GSM8K, max-$D_2$ gives the largest point-estimated gain for both GPT-2
($+1.32$ points) and Llama-1B ($+1.36$ points), while nearby proxies remain
competitive. The single-distribution max-$D_2$ rule therefore remains the
closest operational match to the theoretical $C_B(p_s)$ objective across models.

\begin{table}[!htbp]
\centering
\scriptsize
\caption{\textbf{Semantic-proxy ablation.} The marginal stopping rule is held
fixed. Cells report gain over the compute-matched fixed-width frontier, paired 95\%
interval, and mean width in parentheses. A dash indicates that exact
task-valid answer candidates are unavailable. Purple marks the operational
proxy used by \method{} (ours) in each dataset.}
\label{tab:semantic-proxies}
\setlength{\tabcolsep}{2.2pt}
\begin{tabular}{lrrrrr}
\toprule
Dataset & \shortstack{Answer\\candidates} & \shortstack{Terminal\\token} &
\shortstack{Mean\\token} & \shortstack{Max-$D_2$\\token} &
\shortstack{Max\\marginal} \\
\midrule
\multicolumn{6}{l}{\textit{GPT-2 (124M)}} \\
ProsQA & \textbf{\shortstack{$+2.67\ [1.78,3.62]$\\$(2.182)$}} &
\shortstack{$+0.00\ [0.00,0.00]$\\$(1.000)$} &
\shortstack{$+1.20\ [0.55,1.88]$\\$(1.256)$} &
\shortstack{$+0.27\ [-0.08,0.60]$\\$(3.778)$} &
\shortstack{$+0.30\ [-0.03,0.61]$\\$(3.798)$} \\
MultiArith & --- & \shortstack{$+3.04\ [2.05,3.96]$\\$(2.122)$} &
\shortstack{$+2.16\ [1.32,3.04]$\\$(1.509)$} &
\textbf{\shortstack{$+3.03\ [2.05,3.96]$\\$(2.128)$}} &
\shortstack{$+3.02\ [2.04,3.95]$\\$(2.129)$} \\
GSM8K & --- & \shortstack{$+0.34\ [-0.35,1.07]$\\$(2.231)$} &
\shortstack{$+0.99\ [0.53,1.46]$\\$(1.848)$} &
\textbf{\shortstack{$+1.32\ [0.76,1.88]$\\$(3.289)$}} &
\shortstack{$+1.14\ [0.67,1.62]$\\$(3.706)$} \\
\midrule
\multicolumn{6}{l}{\textit{Llama-3.2 (1B)}} \\
ProsQA & \textbf{\shortstack{$+0.35\ [0.03,0.76]$\\$(1.118)$}} &
\shortstack{$+0.00\ [0.00,0.00]$\\$(1.000)$} &
\shortstack{$+0.00\ [0.00,0.00]$\\$(1.000)$} &
\shortstack{$+0.35\ [0.03,0.75]$\\$(1.132)$} &
\shortstack{$+0.35\ [0.03,0.75]$\\$(1.132)$} \\
MultiArith & --- & \shortstack{$+2.97\ [2.04,3.91]$\\$(1.905)$} &
\shortstack{$+1.16\ [0.58,1.77]$\\$(1.272)$} &
\textbf{\shortstack{$+2.95\ [2.02,3.89]$\\$(1.919)$}} &
\shortstack{$+2.95\ [2.02,3.89]$\\$(1.919)$} \\
GSM8K & --- & \shortstack{$+1.33\ [0.85,1.82]$\\$(3.184)$} &
\shortstack{$+0.64\ [0.34,0.95]$\\$(1.517)$} &
\textbf{\shortstack{$+1.36\ [0.93,1.78]$\\$(3.462)$}} &
\shortstack{$+1.32\ [0.90,1.71]$\\$(3.538)$} \\
\bottomrule
\end{tabular}
\end{table}

\subsection{Answer-level allocation ablation}
\label{sec:answer-level-ablation}

We test whether grouping equivalent answers improves path allocation.
Inspired by semantic entropy  \citep{kuhn2023semantic,farquhar2024detecting,evans2026semie} and Semantic Entropy Probes (\cite{kossen2024semanticprobes}), we fit a linear ridge probe.

We build answer-level training targets offline on GSM8K, MultiArith,
and SVAMP with \coconut{} GPT-2 (124M). For each question $x$, we group
24 saved stochastic completions by their parsed numeric answer,
pooling unparseable outputs in a separate group. With empirical
group frequencies $\hat p_{x,i}$, the target for adding path $b+1$ is
\[
  \hat g_x(b) = \sum_i \hat p_{x,i}^{\,2}(1-\hat p_{x,i})^b,
  \qquad b=1,\ldots,7.
\]

We use five-fold cross-fitting by question. In each fold, the final pre-decoding latent state is standardized using training-fold statistics and
fit a linear ridge probe to predict all seven marginals. The summed
squared-error objective uses a ridge penalty of $n_{\mathrm{train}}$
on the coefficients, excluding the intercept. At inference, the probe reads only the final latent state of the first path. 

For each cap $B_{\max}\in\{2,\ldots,8\}$, we match the probe to
\method{}'s mean path count. We take the running minimum of the
predicted marginals to preserve the order of path additions, then
choose a cutoff to match the budget, mixing over ties if needed.
Both rules use the same deterministic first answer and the same
ordered stochastic path bank. We measure coverage as the percentage
of questions with at least one correct answer. The intervals in
\cref{tab:answer-level-ablation} use 4,000 paired bootstrap resamples
over questions, retaining all three stochastic seeds per question
and holding the fitted scores and allocations fixed.

\begin{figure}[!htbp]
\centering
\includegraphics[width=\linewidth]{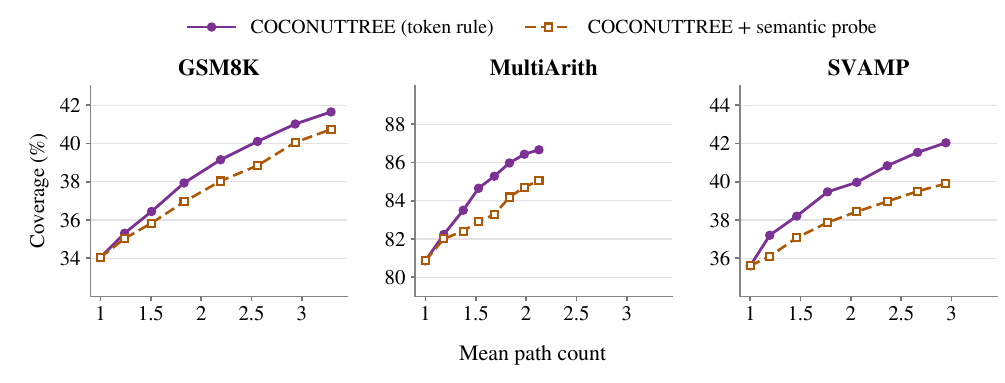}
\caption{\textbf{Coverage at matched mean path counts.}
We compare \method{}'s token-based rule with the answer-level probe
on \coconut{} GPT-2. The curves share the deterministic one-path
baseline. Each subsequent pair of points corresponds to a cap
$B_{\max}\in\{2,\ldots,8\}$ and uses the same mean path count.
The panels span the same number of coverage points, with
dataset-specific vertical ranges.}
\label{fig:answer-level-ablation}
\end{figure}

\begin{table}[!htbp]
\centering
\small
\caption{\textbf{Answer-level allocation at $B_{\max}=8$.}
Coverage is a percentage. $\Delta$ is the token rule minus the
probe in percentage points, with a paired 95\% interval.}
\label{tab:answer-level-ablation}
\begin{tabular}{lrrrr}
\toprule
Dataset & Mean paths & Token rule & Probe & $\Delta$ [95\% CI] \\
\midrule
GSM8K      & 3.29 & 41.65 & 40.74 & $+0.91\ [0.33,1.49]$ \\
MultiArith & 2.13 & 86.67 & 85.06 & $+1.61\ [0.81,2.47]$ \\
SVAMP      & 2.94 & 42.03 & 39.90 & $+2.13\ [1.43,2.87]$ \\
\bottomrule
\end{tabular}
\end{table}

The token rule has higher point-estimated coverage at every tested
cap (\cref{fig:answer-level-ablation}). At $B_{\max}=8$, the gap
ranges from 0.91 to 2.13 percentage points at matched mean path
counts (\cref{tab:answer-level-ablation}).

\FloatBarrier

\subsection[Coverage at matched estimated FLOPs]{Coverage at matched estimated FLOPs}
\label{sec:flops-matched-coverage}

\begin{figure}[!htbp]
\centering
\includegraphics[width=\linewidth]{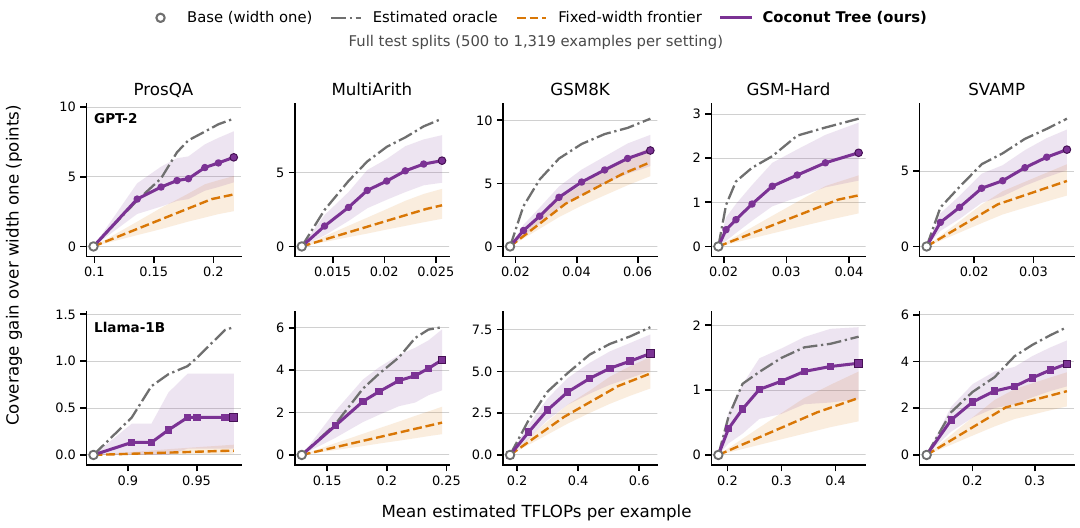}
\caption{\textbf{Coverage--FLOP frontiers.}
Coverage gains are measured over the shared width-one reference (gray
circle). \method{} (purple), the fixed-width frontier (orange), and the
estimated oracle (gray dash-dotted) are compared at matched mean estimated
TFLOPs per example for $B_{\max}=1,\ldots,8$. Shading shows pointwise 95\%
bootstrap intervals for \method{} and the fixed-width frontier.}
\label{fig:adaptive-frontier-flops}
\end{figure}

We compare coverage at matched mean estimated FLOPs, using the cost
model in \cref{sec:wallclock-details}. \Cref{fig:adaptive-frontier-flops}
shows the fixed-width frontier and estimated oracle, and
\cref{fig:matched-allocation-coverage}(b) shows the four calibrated
adaptive baselines and the EDEN mapping.

At $B_{\max}=8$, \method{} outperforms the fixed-width frontier by
$0.35$--$3.02$ percentage points across all ten settings, with paired
95\% intervals above zero. The gain on GPT-2 GSM8K narrows from $1.32$
points at matched path count to $0.93$ at matched FLOPs. Against the
calibrated adaptive baselines, \method{} leads on GSM8K, GSM-Hard, and SVAMP on
both backbones at every cap above one. Results on ProsQA and MultiArith are mixed, with relatively low mean path
counts leaving less room for coverage gains from reallocating extra paths.

\paragraph{Comparison with the EDEN mapping.}
For each dataset and backbone, we compare coverage at the largest mean
FLOP budget that both rules reach with caps up to eight. We match that
budget in expectation by mixing adjacent cap settings when needed and
repeat the match in 2,000 paired example-bootstrap replicates. \method{}
leads by $0.69$--$2.27$ percentage points on GSM8K, GSM-Hard, and SVAMP
across both backbones, with 95\% intervals above zero in all six settings.
On GPT-2 ProsQA, EDEN leads by $0.27$ points (95\% CI $[0.02,0.55]$).
The intervals include zero on Llama-1B ProsQA and both MultiArith settings.
Matching by mean path count yields the same pattern.

\subsection[Final-answer selection]{Final-answer selection}
\label{sec:final-answer-selection}

Our main analysis measures coverage over the predictions
$\mathcal T_B(s)=(a_1,\ldots,a_B)$ from $B$ completed latent paths.
Writing $z_i=\1\{a_i=Y\}$ for the correctness of path $i$, coverage is
$G_B(\mathcal T_B(s),Y)=\max_{1\leq i\leq B} z_i$ (\cref{eqPassK}).
A selector $g_{\mathrm{sel}}$ instead chooses one path index
$j=g_{\mathrm{sel}}(x,\mathcal T_B(s))$, and final-answer accuracy
averages $z_j$ over questions. An oracle selector that chooses a correct
path whenever one exists recovers coverage exactly.

\paragraph{LLM-as-a-judge selection.}
We use GPT-OSS-20B to select one answer from the distinct valid
predictions given the question $x$. The judge is instructed to favor
$a_1$ when unsure. If there is only one valid answer, we return it
directly. We evaluate 500 questions per dataset on both backbones,
with three generation seeds per question. We use the same judge and
prompt for \method{} and all fixed widths, and compare final-answer
accuracy against the fixed-width frontier at the same mean path count.

\begin{figure}[!htbp]
\centering
\includegraphics[width=\linewidth]{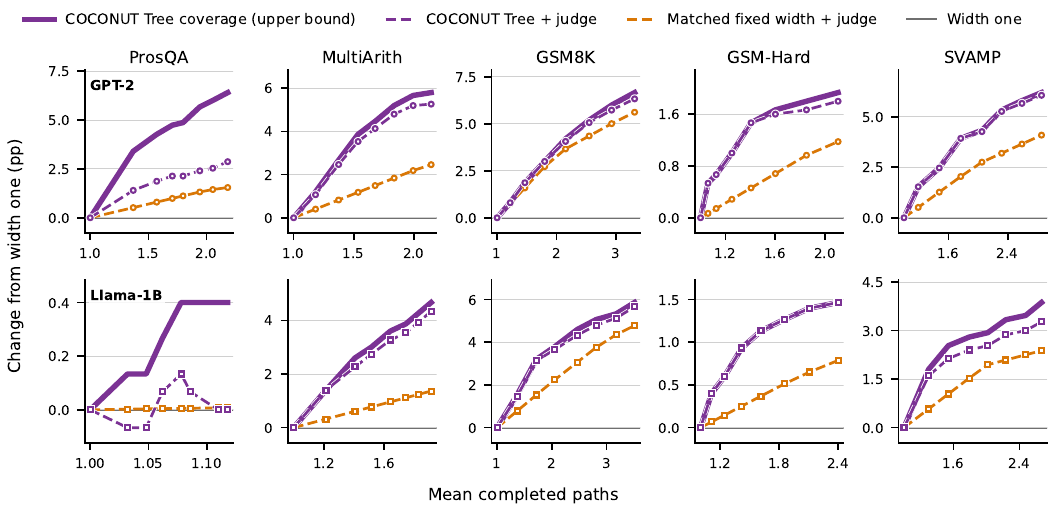}
\caption{\textbf{Final-answer accuracy at matched mean
path counts.} Dashed curves show accuracy with the same GPT-OSS-20B
selector for \textcolor{ctpurple}{\method{}} and the
\textcolor{ctorange}{fixed-width frontier}. The solid purple curve
shows \method{}'s coverage, the accuracy attainable by an oracle
selector. All curves show percentage-point changes from the shared
width-one reference (gray) for $B_{\max}=1,\ldots,8$.}
\label{fig:final-answer-selection}
\end{figure}

At $B_{\max}=8$, \method{} with GPT-OSS-20B achieves higher final-answer
accuracy than the matched fixed-width frontier in nine of ten settings,
with paired 95\% bootstrap intervals for the difference above zero in
eight (\cref{fig:final-answer-selection}). On binary ProsQA, coverage
can count both candidates as a successful set, whereas the judge must
choose one. On GPT-2, adaptive allocation raises final-answer accuracy
from $80.95\%$ to $82.27\%$. On Llama-1B, both policies achieve about
$97.6\%$.

\paragraph{Other selectors.}
Using Gemma 4 12B on the same questions with the same selection prompt,
\method{} improves final-answer accuracy over the matched fixed-width
frontier by $0.24$--$2.97$ percentage points across the eight arithmetic
settings at $B_{\max}=8$. On ProsQA, the point estimates favor fixed
width on both backbones. Plurality voting and giving the first answer
an extra vote yield no consistent accuracy advantage for adaptive
allocation.

\FloatBarrier

\section{Architecture Transfer}
\label{sec:architecture-transfer}

We evaluate architectural transfer using additional latent-reasoning models. Checkpoint and adapter details are given in
Appendix~\ref{sec:implementation-details}. Every transfer condition uses the
complete test split, stochastic seeds 0, 1, and 2, $B_{\max}=8$, the same
derived threshold, compute matching, and example-cluster bootstrap as the
primary experiments. ProsQA uses exact candidate probabilities, while
arithmetic tasks use the max-$D_2$ vocabulary proxy. No component of the
allocation rule is retuned.

\paragraph{Per-dataset results.}
\Cref{tab:architecture-transfer} reports both transfer tests. Separation
compares independent and shared-state continuation at $B=8$ with equal model
compute. Adaptive allocation is compared with the compute-matched fixed-width
frontier at its realized mean width.

\begin{table}[!htbp]
\centering
\scriptsize
\caption{\textbf{Per-dataset architectural transfer.}
Separation compares separate and shared-state continuation at $B=8$.
Adaptive results compare \method{} with the compute-matched fixed-width
frontier. Coverage and differences are percentage points. Bold coverage is
higher within each comparison; bold differences have paired 95\% intervals
excluding zero.}
\label{tab:architecture-transfer}
\setlength{\tabcolsep}{2.4pt}
\renewcommand{\arraystretch}{1.02}
\begin{tabular}{
@{}l
rrr
@{\hspace{5pt}{\color{black!20}\vrule}\hspace{5pt}}
rrrr@{}
}
\toprule
&
\multicolumn{3}{c}{\textbf{\separationquestion}} &
\multicolumn{4}{c}{\textbf{\efficiencyquestion}} \\
\cmidrule(lr){2-4}\cmidrule(l){5-8}
Dataset
& Shared
& Separate
& \shortstack{$\Delta$\\\textnormal{[95\% CI]}}
& \shortstack{Mean\\width}
& \shortstack{\textbf{\method{}}\\(ours)}
& \shortstack{Fixed\\frontier}
& \shortstack{$\Delta$\\\textnormal{[95\% CI]}} \\
\midrule

\multicolumn{8}{@{}l}{\textit{\codi{} with GPT-2 (124M)}} \\
ProsQA
& 82.9 & \textbf{90.9}
& \textbf{$+8.0\ [ +6.2,+9.9 ]$}
& 1.466 & \textbf{86.40} & 82.89
& \textbf{$+3.51\ [ +2.39,+4.63 ]$} \\

MultiArith
& 94.4 & \textbf{97.7}
& \textbf{$+3.3\ [ +2.3,+4.4 ]$}
& 1.414 & \textbf{95.52} & 92.38
& \textbf{$+3.14\ [ +2.11,+4.19 ]$} \\

GSM8K
& 46.2 & \textbf{52.5}
& \textbf{$+6.3\ [ +5.3,+7.3 ]$}
& 2.886 & \textbf{48.72} & 46.92
& \textbf{$+1.80\ [ +1.16,+2.45 ]$} \\

GSM-Hard
& 10.3 & \textbf{11.8}
& \textbf{$+1.5\ [ +1.0,+2.1 ]$}
& 1.684 & \textbf{10.77} & 9.79
& \textbf{$+0.98\ [ +0.60,+1.40 ]$} \\

SVAMP
& 43.6 & \textbf{48.8}
& \textbf{$+5.2\ [ +4.1,+6.3 ]$}
& 2.792 & \textbf{46.63} & 45.08
& \textbf{$+1.55\ [ +1.07,+2.06 ]$} \\

\midrule
\multicolumn{8}{@{}l}{\textit{\codi{} with Llama-1B}} \\
ProsQA
& 99.0 & \textbf{99.4}
& \textbf{$+0.4\ [ +0.1,+0.8 ]$}
& 1.040 & \textbf{99.33} & 99.01
& $+0.32\ [ +0.00,+0.87 ]$ \\

MultiArith
& 96.8 & \textbf{97.7}
& \textbf{$+0.9\ [ +0.3,+1.6 ]$}
& 1.179 & \textbf{97.53} & 96.78
& \textbf{$+0.75\ [ +0.17,+1.45 ]$} \\

GSM8K
& 57.2 & \textbf{61.2}
& \textbf{$+3.9\ [ +3.2,+4.7 ]$}
& 2.552 & \textbf{59.16} & 57.91
& \textbf{$+1.25\ [ +0.83,+1.68 ]$} \\

GSM-Hard
& 13.2 & \textbf{14.2}
& \textbf{$+1.0\ [ +0.7,+1.4 ]$}
& 2.024 & \textbf{13.67} & 13.02
& \textbf{$+0.65\ [ +0.35,+0.94 ]$} \\

SVAMP
& 61.3 & \textbf{65.1}
& \textbf{$+3.7\ [ +2.8,+4.7 ]$}
& 2.392 & \textbf{63.63} & 62.41
& \textbf{$+1.22\ [ +0.76,+1.68 ]$} \\

\midrule
\multicolumn{8}{@{}l}{\textit{\colar{} with Llama-1B (arithmetic)}} \\
MultiArith
& 82.2 & \textbf{95.1}
& \textbf{$+12.9\ [ +11.0,+14.9 ]$}
& 1.097 & \textbf{93.22} & 92.07
& \textbf{$+1.14\ [ +0.52,+1.87 ]$} \\

GSM8K
& 34.3 & \textbf{39.9}
& \textbf{$+5.6\ [ +4.1,+7.0 ]$}
& 1.781 & 42.63 & \textbf{42.66}
& $-0.03\ [ -0.46,+0.29 ]$ \\

GSM-Hard
& 7.6 & \textbf{9.7}
& \textbf{$+2.2\ [ +1.4,+3.0 ]$}
& 2.024 & 9.45 & \textbf{9.64}
& $-0.19\ [ -0.48,+0.01 ]$ \\

SVAMP
& 53.2 & \textbf{63.6}
& \textbf{$+10.4\ [ +8.7,+12.0 ]$}
& 1.593 & \textbf{56.73} & 56.53
& $+0.20\ [ -0.42,+0.75 ]$ \\

\bottomrule
\end{tabular}
\end{table}

\FloatBarrier

\paragraph{\separationquestion.}
Separate continuation exceeds the equal-compute shared-state control in all
fourteen transfer conditions, with every paired interval excluding zero. Gains
range from 0.4--8.0 points across the ten \codi{} conditions and 2.2--12.9
points across the four supported \colar{} conditions. Together with the ten
\coconut{} conditions in \cref{tab:scaled-main}, this gives positive
separation effects in all 24 evaluated conditions.

\paragraph{\efficiencyquestion.}
Adaptive allocation transfers strongly to \codi{}: all ten point estimates
are positive and nine intervals exclude zero. The remaining Llama ProsQA
interval touches zero in a near-ceiling condition with 99.0\% width-one
coverage. Transfer to \colar{} is mixed: MultiArith improves clearly, SVAMP
has a small uncertain positive estimate, and GSM8K and GSM-Hard match the
compute-matched fixed-width frontier.

For \colar{}, above-threshold expansion opportunities yield 13.69 versus
0.70 points of marginal coverage on MultiArith
(difference CI $[+7.00,+20.21]$), but 1.78 versus 1.41 points on GSM8K
(CI $[-0.15,+0.93]$). Separation therefore transfers broadly, while the strength of adaptive gains
varies with how accurately the zero-extra-pass output-token distribution ranks
marginal expansion value.

\end{document}

%% file: math_commands.tex

\usepackage{amsmath,amsfonts,bm}









\def\eqref#1{equation~\ref{#1}}









\def\1{\bm{1}}










\DeclareMathAlphabet{\mathsfit}{\encodingdefault}{\sfdefault}{m}{sl}
\SetMathAlphabet{\mathsfit}{bold}{\encodingdefault}{\sfdefault}{bx}{n}











\newcommand{\R}{\mathbb{R}}



%% file: figures/fig1.tex

\pgfmathsetlengthmacro{\ctunitx}{(\linewidth-.7pt)/11.3}%
\begin{tikzpicture}[
    x=\ctunitx,
    y=.76cm,
    font=\sffamily\scriptsize,
    panel/.style={rounded corners=3pt, line width=.7pt},
    state/.style={circle, draw=#1, fill=white, line width=.55pt,
                  minimum size=3.7mm, inner sep=0pt},
    flow/.style={-{Latex[length=1.25mm,width=.9mm]}, line width=.52pt},
    path/.style={-{Latex[length=1.05mm,width=.8mm]}, line width=.45pt},
    widthbox/.style={rounded corners=1.3pt, draw=ctpurple!45,
                     fill=white, line width=.5pt,
                     minimum width=7.3mm, minimum height=5.3mm},
]

\newcommand{\ctpaths}[6]{%
  \node[state=#5] at (#1,#2) {$s$};
  \ifnum#4=1
    \draw[path,#5] ({#1+.19},#2) -- ({#3-.09},#2);
    \ifnum#6=1
      \node[text=#5,inner sep=0pt,font=\sffamily\scriptsize]
        at (#3,#2) {$\star$};
    \else
      \draw[#5,line width=.48pt,fill=white]
        (#3,#2) circle (.95pt);
    \fi
  \else
    \pgfmathsetmacro{\ctspread}{ifthenelse(#4>4,.31,.205)}
    \foreach \j in {1,...,#4}{%
      \pgfmathsetmacro{\ctoff}
        {\ctspread-2*\ctspread*(\j-1)/(#4-1)}
      \draw[path,#5]
        ({#1+.19},#2) -- ({#3-.09},{#2+\ctoff});
      \ifnum\j=#6
        \node[text=#5,inner sep=0pt,font=\sffamily\scriptsize]
          at (#3,{#2+\ctoff}) {$\star$};
      \else
        \draw[#5,line width=.42pt,fill=white]
          (#3,{#2+\ctoff}) circle (.76pt);
      \fi
    }
  \fi
}

\newcommand{\ctbarsone}[2]{%
  \fill[ctpurple!78]
    (#1,{#2-.20}) rectangle ({#1+.09},{#2+.20});
  \fill[ctpurple!36]
    ({#1+.14},{#2-.20}) rectangle ({#1+.23},{#2-.18});
}
\newcommand{\ctbarstwo}[2]{%
  \fill[ctpurple!78]
    (#1,{#2-.20}) rectangle ({#1+.09},{#2+.20});
  \fill[ctpurple!47]
    ({#1+.14},{#2-.20}) rectangle ({#1+.23},{#2-.10});
}
\newcommand{\ctbarsthree}[2]{%
  \foreach \dx in {0,.12,.24,.36}{
    \fill[ctpurple!65]
      ({#1+\dx},{#2-.20}) rectangle ({#1+\dx+.075},{#2+.20});
  }
}

\newcommand{\ctscoreone}[2]{%
  \draw[ctgray!72,densely dashed,line width=.42pt]
    (#1,{#2-.085}) -- ({#1+.72},{#2-.085});
  \draw[ctpurple,line width=.75pt]
    plot coordinates {
      (#1,{#2-.175})
      ({#1+.12},{#2-.205})
      ({#1+.24},{#2-.206})
      ({#1+.36},{#2-.206})
      ({#1+.48},{#2-.206})
      ({#1+.60},{#2-.206})
      ({#1+.72},{#2-.206})
    };
  \foreach \xx/\yy in {
    0/-.175,.12/-.205,.24/-.206,.36/-.206,
    .48/-.206,.60/-.206,.72/-.206
  }{
    \fill[white,draw=ctpurple,line width=.4pt]
      ({#1+\xx},{#2+\yy}) circle (.7pt);
  }
}
\newcommand{\ctscoretwo}[2]{%
  \draw[ctgray!72,densely dashed,line width=.42pt]
    (#1,{#2-.085}) -- ({#1+.72},{#2-.085});
  \draw[ctpurple,line width=.75pt]
    plot coordinates {
      (#1,{#2+.255})
      ({#1+.12},{#2-.060})
      ({#1+.24},{#2-.132})
      ({#1+.36},{#2-.155})
      ({#1+.48},{#2-.167})
      ({#1+.60},{#2-.175})
      ({#1+.72},{#2-.181})
    };
  \foreach \xx/\yy in {
    0/.255,.12/-.060,.24/-.132,.36/-.155,
    .48/-.167,.60/-.175,.72/-.181
  }{
    \fill[white,draw=ctpurple,line width=.4pt]
      ({#1+\xx},{#2+\yy}) circle (.7pt);
  }
}
\newcommand{\ctscorethree}[2]{%
  \draw[ctgray!72,densely dashed,line width=.42pt]
    (#1,{#2-.085}) -- ({#1+.72},{#2-.085});
  \draw[ctpurple,line width=.75pt]
    plot coordinates {
      (#1,{#2+.335})
      ({#1+.12},{#2+.200})
      ({#1+.24},{#2+.100})
      ({#1+.36},{#2+.025})
      ({#1+.48},{#2-.032})
      ({#1+.60},{#2-.074})
      ({#1+.72},{#2-.106})
    };
  \foreach \xx/\yy in {
    0/.335,.12/.200,.24/.100,.36/.025,
    .48/-.032,.60/-.074,.72/-.106
  }{
    \fill[white,draw=ctpurple,line width=.4pt]
      ({#1+\xx},{#2+\yy}) circle (.7pt);
  }
}

\node[font=\sffamily\bfseries\scriptsize] at (5.70,6.12)
  {Fixed policies preselect width; \method{} derives it per state};

\filldraw[panel,draw=ctgray!30,fill=ctgray!3]
  (.05,.48) rectangle (2.20,5.75);

\node[font=\sffamily\bfseries\scriptsize,text=ctgray]
  at (1.125,5.52) {\coconut{}};
\node[font=\sffamily\tiny,text=ctgray]
  at (1.125,5.10) {one path per state};

\foreach \yy/\ii/\ok in {4.25/1/1,3.25/2/0,2.25/3/0}{%
  \node[anchor=west,text=ctgray,font=\sffamily\tiny]
    at (.15,\yy) {$s_{\ii}$};
  \ctpaths{.62}{\yy}{1.88}{1}{ctgray!78}{\ok}
}

\node[font=\sffamily\tiny,text=ctgray]
  at (1.125,.78) {preselected width};

\filldraw[panel,draw=ctorange!35,fill=ctorange!5]
  (2.35,.48) rectangle (4.82,5.75);

\node[font=\sffamily\bfseries\scriptsize,text=ctorange!88!black]
  at (3.585,5.52) {\latenttts{}};
\node[font=\sffamily\tiny,text=ctorange!88!black]
  at (3.585,5.10) {fixed $B=B_0=8$};

\foreach \yy/\ii in {4.25/1,3.25/2,2.25/3}{%
  \node[anchor=west,text=ctgray,font=\sffamily\tiny]
    at (2.45,\yy) {$s_{\ii}$};
  \ctpaths{2.92}{\yy}{4.52}{8}{ctorange!88!black}{4}
}

\node[font=\sffamily\tiny,text=ctorange!88!black]
  at (3.585,.78) {preselected width};

\filldraw[panel,draw=ctpurple!32,fill=ctpurple!4]
  (4.97,.48) rectangle (11.35,5.75);

\node[font=\sffamily\bfseries\scriptsize,text=ctpurple]
  at (8.16,5.52) {\method{} (ours)};
\node[font=\sffamily\tiny,text=ctpurple]
  at (8.16,5.19) {derive $B(s)$ locally from output probabilities};

\node[
  font=\sffamily\bfseries\tiny,text=ctgray,
  align=center,text width=.9cm
] at (5.56,4.64) {proxy\\[-1pt]$\hat p_s$};

\node[
  font=\sffamily\bfseries\tiny,text=ctgray,
  align=center,text width=1.2cm
] at (6.49,4.64) {marginal\\[-1pt]$g_s(b)$};

\node[
  font=\sffamily\bfseries\tiny,text=ctgray,
  align=center,text width=.8cm
] at (7.43,4.64) {derived\\[-1pt]width};

\node[
  font=\sffamily\bfseries\tiny,text=ctgray,
  align=center,text width=2.2cm
] at (9.63,4.64) {separate complete\\[-1pt]continuations};

\node[anchor=west,text=ctgray,font=\sffamily\tiny]
  at (4.99,4.02) {$s_1$};
\ctbarsone{5.43}{4.02}
\draw[flow,ctpurple] (5.85,4.02) -- (6.06,4.02);
\ctscoreone{6.10}{4.02}
\node[anchor=east,text=ctgray,font=\sffamily\tiny]
  at (6.16,3.68) {$\lambda$};
\draw[flow,ctpurple] (6.88,4.02) -- (7.10,4.02);
\node[widthbox,text=ctpurple,font=\sffamily\bfseries\tiny]
  at (7.43,4.02) {$B=1$};
\draw[flow,ctpurple] (7.78,4.02) -- (7.94,4.02);
\ctpaths{8.18}{4.02}{11.05}{1}{ctpurple}{1}

\node[anchor=west,text=ctgray,font=\sffamily\tiny]
  at (4.99,3.02) {$s_2$};
\ctbarstwo{5.43}{3.02}
\draw[flow,ctpurple] (5.85,3.02) -- (6.06,3.02);
\ctscoretwo{6.10}{3.02}
\node[anchor=east,text=ctgray,font=\sffamily\tiny]
  at (6.16,2.68) {$\lambda$};
\draw[flow,ctpurple] (6.88,3.02) -- (7.10,3.02);
\node[widthbox,text=ctpurple,font=\sffamily\bfseries\tiny]
  at (7.43,3.02) {$B=3$};
\draw[flow,ctpurple] (7.78,3.02) -- (7.94,3.02);
\ctpaths{8.18}{3.02}{11.05}{3}{ctpurple}{2}

\node[anchor=west,text=ctgray,font=\sffamily\tiny]
  at (4.99,2.02) {$s_3$};
\ctbarsthree{5.39}{2.02}
\draw[flow,ctpurple] (5.85,2.02) -- (6.06,2.02);
\ctscorethree{6.10}{2.02}
\node[anchor=east,text=ctgray,font=\sffamily\tiny]
  at (6.16,1.68) {$\lambda$};
\draw[flow,ctpurple] (6.88,2.02) -- (7.10,2.02);
\node[widthbox,text=ctpurple,font=\sffamily\bfseries\tiny]
  at (7.43,2.02) {$B=7$};
\draw[flow,ctpurple] (7.78,2.02) -- (7.94,2.02);
\ctpaths{8.18}{2.02}{11.05}{7}{ctpurple}{3}

\node[font=\sffamily\bfseries\tiny,text=ctpurple]
  at (8.16,1.16)
  {$B(s)=1+\#\{b:g_s(b;\hat p_s)>\lambda(B_{\max})\}\leq B_{\max}$};

\node[font=\sffamily\tiny,text=ctgray]
  at (8.16,.78)
  {cap-derived $\bullet$ no branch training $\bullet$ no calibration};

\end{tikzpicture}

%% file: bib.bib
@inproceedings{hao2024coconut,
  title={Training Large Language Models to Reason in a Continuous Latent Space},
  author={Hao, Shibo and Sukhbaatar, Sainbayar and Su, DiJia and Li, Xian and Hu, Zhiting and Weston, Jason E. and Tian, Yuandong},
  booktitle={Second Conference on Language Modeling},
  year={2025},
  url={https://openreview.net/forum?id=Itxz7S4Ip3}
}

@inproceedings{wei2022cot,
  title={Chain-of-Thought Prompting Elicits Reasoning in Large Language Models},
  author={Wei, Jason and Wang, Xuezhi and Schuurmans, Dale and Bosma, Maarten and Xia, Fei and Chi, Ed and Le, Quoc V. and Zhou, Denny},
  booktitle={Advances in Neural Information Processing Systems},
  year={2022}
}

@inproceedings{
kuhn2023semantic,
title={Semantic Uncertainty: Linguistic Invariances for Uncertainty Estimation in Natural Language Generation},
author={Lorenz Kuhn and Yarin Gal and Sebastian Farquhar},
booktitle={The Eleventh International Conference on Learning Representations },
year={2023},
url={https://openreview.net/forum?id=VD-AYtP0dve}
}

@inproceedings{kossen2024semanticprobes,
      title={Semantic Entropy Probes: Robust and Cheap Hallucination Detection in {LLMs}},
      author={Jannik Kossen and Jiatong Han and Muhammed Razzak and Lisa Schut and Shreshth Malik and Yarin Gal},
      year={2024},
      booktitle={ICML 2024 Workshop on Foundation Models in the Wild},
      url={https://openreview.net/pdf?id=Zd0XLr6JKn}
}

@inproceedings{shen2025codi,
  title={{CODI}: Compressing Chain-of-Thought into Continuous Space via Self-Distillation},
  author={Shen, Zhenyi and Yan, Hanqi and Zhang, Linhai and Hu, Zhanghao and Du, Yali and He, Yulan},
  booktitle={Proceedings of the 2025 Conference on Empirical Methods in Natural Language Processing},
  pages={677--693},
  address={Suzhou, China},
  publisher={Association for Computational Linguistics},
  month={nov},
  year={2025},
  doi={10.18653/v1/2025.emnlp-main.36},
  url={https://aclanthology.org/2025.emnlp-main.36/}
}

@inproceedings{tan2025colar,
  title={Think Silently, Think Fast: Dynamic Latent Compression of {LLM} Reasoning Chains},
  author={Tan, Wenhui and Li, Jiaze and Ju, Jianzhong and Luo, Zhenbo and Song, Ruihua and Luan, Jian},
  booktitle={Advances in Neural Information Processing Systems},
  volume={38},
  year={2025},
  url={https://proceedings.neurips.cc/paper_files/paper/2025/hash/0706261aedab63814a2b73c32564b4c4-Abstract-Conference.html}
}

@inproceedings{you2025latenttts,
  title={Parallel Test-Time Scaling for Latent Reasoning Models},
  author={You, Runyang and Li, Yongqi and Liu, Meng and Wang, Wenjie and Nie, Liqiang and Li, Wenjie},
  booktitle={Proceedings of the 64th Annual Meeting of the Association for Computational Linguistics (Volume 1: Long Papers)},
  pages={44703--44717},
  address={San Diego, California, United States},
  publisher={Association for Computational Linguistics},
  month={jul},
  year={2026},
  doi={10.18653/v1/2026.acl-long.2069},
  url={https://aclanthology.org/2026.acl-long.2069/}
}

@inproceedings{wang2026gts,
  title={{GTS}: Inference-Time Scaling of Latent Reasoning with a Learnable {Gaussian} Thought Sampler},
  author={Wang, Minghan and Bai, Ye and Vu, Thuy-Trang and Shareghi, Ehsan and Haffari, Gholamreza},
  booktitle={Proceedings of the 2026 Conference on Empirical Methods in Natural Language Processing},
  pages={7861--7884},
  publisher={Association for Computational Linguistics},
  url={https://aclanthology.org/2026.emnlp-main.341/},
  year={2026}
}

@article{ning2025adaptive,
  title={Learning When to Stop: Adaptive Latent Reasoning via Reinforcement Learning},
  author={Ning, Alex and Kuo, Yen-Ling and Gomes, Gabe},
  journal={arXiv preprint arXiv:2511.21581},
  year={2025}
}

@inproceedings{wuteng2025pccot,
  title={Parallel Continuous Chain-of-Thought with {Jacobi} Iteration},
  author={Wu, Haoyi and Teng, Zhihao and Tu, Kewei},
  booktitle={Proceedings of the 2025 Conference on Empirical Methods in Natural Language Processing},
  pages={914--926},
  address={Suzhou, China},
  publisher={Association for Computational Linguistics},
  month={nov},
  year={2025},
  doi={10.18653/v1/2025.emnlp-main.47},
  url={https://aclanthology.org/2025.emnlp-main.47/}
}

@inproceedings{wei2025simcot,
  title={{SIM-CoT}: Supervised Implicit Chain-of-Thought},
  author={Wei, Xilin and Liu, Xiaoran and Zang, Yuhang and Dong, Xiaoyi and Cao, Yuhang and Wang, Jiaqi and Qiu, Xipeng and Lin, Dahua},
  booktitle={International Conference on Learning Representations},
  year={2026},
  url={https://openreview.net/forum?id=6YRJ4jmVQl}
}

@inproceedings{gozeten2025continuous,
  title={Continuous Chain of Thought Enables Parallel Exploration and Reasoning},
  author={Gozeten, Halil Alperen and Ildiz, M. Emrullah and Zhang, Xuechen and Harutyunyan, Hrayr and Rawat, Ankit Singh and Oymak, Samet},
  booktitle={International Conference on Learning Representations},
  year={2026},
  url={https://openreview.net/forum?id=sTPKDKn5ig}
}

@article{xu2025softcotpp,
  title={{SoftCoT++}: Test-Time Scaling with Soft Chain-of-Thought Reasoning},
  author={Xu, Yige and Guo, Xu and Zeng, Zhiwei and Miao, Chunyan},
  journal={arXiv preprint arXiv:2505.11484},
  year={2025}
}

@article{li2026later,
  title={{LaTER}: Efficient Test-Time Reasoning via Latent Exploration and Explicit Verification},
  author={Li, Xuan and Wang, Yining and Liu, Yuchen and Liu, Guanjun and Qiu, Delai and Liu, Shengping and Liang, Jiaen and Huang, Wei and Yu, Jun and Zhu, Junnan},
  journal={arXiv preprint arXiv:2605.07315},
  year={2026}
}

@article{zou2026ltf,
  title={Latent Thought Flow: Efficient Latent Reasoning in Large Language Models},
  author={Zou, Xiandong and Huang, Jing and Li, Jianshu and Zhou, Pan},
  journal={arXiv preprint arXiv:2606.16222},
  year={2026}
}

@inproceedings{yao2023tot,
  title={Tree of Thoughts: Deliberate Problem Solving with Large Language Models},
  author={Yao, Shunyu and Yu, Dian and Zhao, Jeffrey and Shafran, Izhak and Griffiths, Thomas L. and Cao, Yuan and Narasimhan, Karthik},
  booktitle={Advances in Neural Information Processing Systems},
  year={2023}
}

@inproceedings{evans2026eden,
  title={Entropy-Informed Decoding: Adaptive Information-Driven Branching},
  author={Evans, Benjamin Patrick and Ganesh, Sumitra and Ardon, Leo},
  booktitle={Proceedings of the 43rd International Conference on Machine Learning},
  volume={306},
  series={Proceedings of Machine Learning Research},
  pages={28411--28432},
  publisher={PMLR},
  url={https://proceedings.mlr.press/v306/evans26a.html},
  year={2026}
}

@inproceedings{evans2026semie,
  title={{SEMIE}: Semantic Entropy-Informed Decoding},
  author={Evans, Benjamin Patrick and Ganesh, Sumitra and Ardon, Leo},
  booktitle={ICLR 2026 Workshop on Latent and Implicit Thinking},
  year={2026},
  url={https://openreview.net/forum?id=w8vTkT6NkT}
}

@inproceedings{wang2025forkingtokens,
title={Beyond the 80/20 Rule: High-Entropy Minority Tokens Drive Effective Reinforcement Learning for {LLM} Reasoning},
author={Shenzhi Wang and Le Yu and Chang Gao and Chujie Zheng and Shixuan Liu and Rui Lu and Kai Dang and Xiong-Hui Chen and Jianxin Yang and Zhenru Zhang and Yuqiong Liu and An Yang and Andrew Zhao and Yang Yue and Shiji Song and Bowen Yu and Gao Huang and Junyang Lin},
booktitle={The Thirty-ninth Annual Conference on Neural Information Processing Systems},
year={2025},
url={https://openreview.net/forum?id=yfcpdY4gMP}
}

@inproceedings{scalena2026eager,
  title = 	 {{EAG}er: Entropy-Aware {GE}ne{R}ation for Adaptive Inference-Time Scaling},
  author =       {Scalena, Daniel and Zotos, Leonidas and Fersini, Elisabetta and Nissim, Malvina and \"{U}st\"{u}n, Ahmet},
  booktitle = 	 {Proceedings of the 43rd International Conference on Machine Learning},
  pages = 	 {108078--108092},
  year = 	 {2026},
  editor = 	 {Zhang, Tong and Dudik, Miroslav and Jaggi, Martin and Agarwal, Alekh and Li, Sharon and Schuurmans, Dale and Zhu, Jerry and Berkenkamp, Felix and Dong, Hanze and Bietti, Alberto},
  volume = 	 {306},
  series = 	 {Proceedings of Machine Learning Research},
  month = 	 {06--11 Jul},
  publisher =    {PMLR},
  url = 	 {https://proceedings.mlr.press/v306/scalena26a.html},
}

@inproceedings{xu2026dts,
  title = 	 {{DTS}: Enhancing Large Reasoning Models via Decoding Tree Sketching},
  author =       {Xu, Zicheng and Lou, Xiuyi and Wang, Guanchu and Chuang, Yu-Neng and Luo, Feng and Zheng, Guangyao and Szalay, Alex and Liu, Zirui and Braverman, Vladimir},
  booktitle = 	 {Proceedings of the 43rd International Conference on Machine Learning},
  pages = 	 {141502--141518},
  year = 	 {2026},
  editor = 	 {Zhang, Tong and Dudik, Miroslav and Jaggi, Martin and Agarwal, Alekh and Li, Sharon and Schuurmans, Dale and Zhu, Jerry and Berkenkamp, Felix and Dong, Hanze and Bietti, Alberto},
  volume = 	 {306},
  series = 	 {Proceedings of Machine Learning Research},
  month = 	 {06--11 Jul},
  publisher =    {PMLR},
  url = 	 {https://proceedings.mlr.press/v306/xu26al.html},
}

@inproceedings{wangzhou2024cotdecoding,
title={Chain-of-Thought Reasoning Without Prompting},
author={Xuezhi Wang and Denny Zhou},
booktitle={The Thirty-eighth Annual Conference on Neural Information Processing Systems},
year={2024},
url={https://openreview.net/forum?id=4Zt7S0B0Jp}
}

@article{farquhar2024detecting,
  title={Detecting hallucinations in large language models using semantic entropy},
  author={Farquhar, Sebastian and Kossen, Jannik and Kuhn, Lorenz and Gal, Yarin},
  journal={Nature},
  volume={630},
  number={8017},
  pages={625--630},
  year={2024},
  publisher={Nature Publishing Group UK, London}
}
